\documentclass[sigconf, nonacm]{acmart}
\usepackage{pvldb}

\usepackage{algorithm}
\usepackage{algpseudocode}
\usepackage{enumitem}
\renewcommand\vldbavailabilityurl{https://github.com/LittleHealth/rolling-kv}

\AtEndPreamble{%
  \theoremstyle{acmdefinition}%
  \newtheorem{assumption}[theorem]{Assumption}%
  \newtheorem{remark}[theorem]{Remark}%
  \theoremstyle{acmplain}%
}

\begin{document}
\title{Rolling KV Caches for Efficient Streaming Inference of Time-Series Foundation Models}

\author{Xiaojian Zhang}
\affiliation{%
  \institution{Tsinghua University}
  \city{}
  \country{}
}
\email{xj-zhang24@mails.tsinghua.edu.cn}

\author{Shaoxu Song}
\authornote{Shaoxu Song (\url{https://sxsong.github.io/}) is the corresponding author.}
\affiliation{%
  \institution{Tsinghua University}
  \city{}
  \country{}
}
\email{sxsong@tsinghua.edu.cn}

\author{Jianmin Wang}
\affiliation{%
\institution{Tsinghua University}
  \city{}
  \country{}
}
\email{jimwang@tsinghua.edu.cn}

\begin{abstract}
Time-series foundation models provide accurate zero-shot forecasts, but
streaming inference is expensive because each arrival slides the input by
one patch while conventional inference re-encodes the entire window.
Append-only language-model KV caching is inapplicable because a slide also
evicts the oldest patch and leaves the surviving states stale. We introduce
a rolling KV cache that treats cross-window reuse as bounded staleness.
Per-layer KV states reside in a ring buffer; each fast update evicts one
slot, retains the survivors, and encodes only the new patch, while a full
refresh every $R$ requests resets the error. We identify two error sources,
the changed context of surviving patches and stale KV states read by the new
patch, and derive a conditional finite-reuse bound that maps a cache-error
budget to a reuse age. On TimesFM-3.0, rolling reuse matches full-recompute
accuracy with $5.2\times$--$6.6\times$ lower latency; spending a fixed
latency budget on four times more history reduces forecast error by $17\%$.
Across nine checkpoints and seven datasets, fixed-period operating points yield
$1.4\times$--$5.2\times$ speedups with median error changes below $6\%$,
and below $1\%$ for four checkpoints. Per-series context and refresh
selection reaches $1.3\times$--$7.4\times$ speedup within a $2\%$ error
budget, demonstrating that refresh policies must be calibrated per workload.
\end{abstract}

\maketitle
\vldbtopmatter

\begin{figure*}[t]
\includegraphics[width=.9\linewidth]{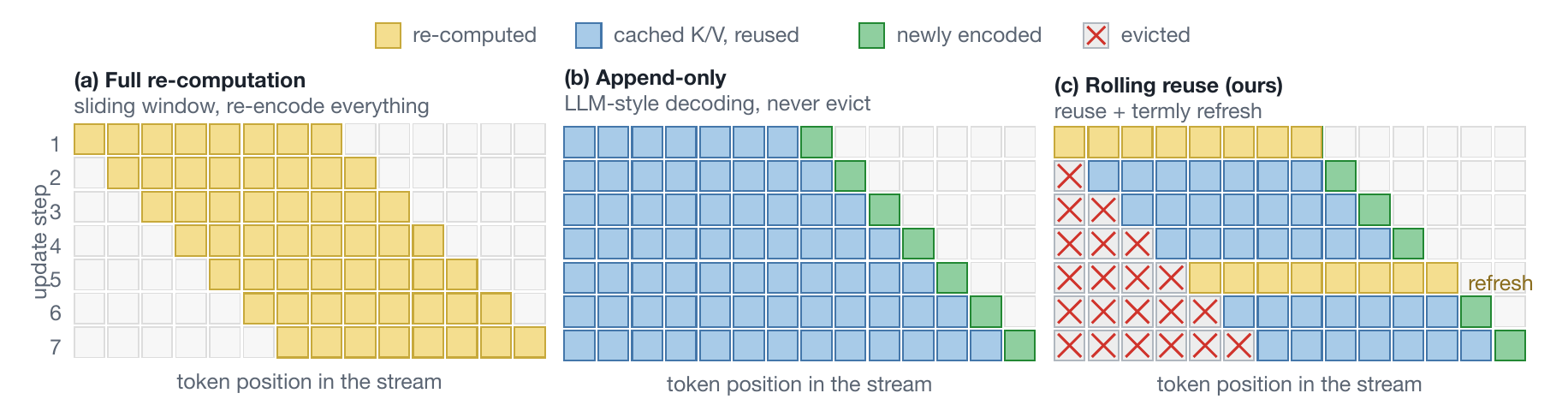}
\caption{Three cache regimes for a streaming Transformer forecaster.  Rows
are successive update steps; cells are token slots, one per patch.  (a) Full
re-computation re-encodes the entire $N$-patch window at every update.
(b) Append-only decoding never evicts, so cached key/value (K/V) states
stay exact and each step encodes one new token.  (c) Rolling reuse (ours)
evicts the oldest slot, reuses the cached K/V states of the $N-1$
survivors, and encodes only the new patch; periodic full refreshes cap the
staleness accumulated between cycles.}
\Description{Three row-wise diagrams compare full recomputation, exact
append-only KV caching, and the proposed rolling cache with periodic full
refreshes.}
\label{fig:motivation}
\end{figure*}

\section{Introduction}

\paragraph{Motivation.}
An online forecaster acts as a continuously evaluated prediction query:
each arrival advances a sliding window and requests a new result.  Time-series foundation models (TSFMs) tokenize the window into patches and
apply causal self-attention~\cite{vaswani2017attention,nie2023patchtst},
providing zero-shot forecasts without per-dataset
training~\cite{das2024timesfm,liu2024timer,shi2025timemoe,liu2025sundial,
khwaja2026toto2,liu2025timerxl,liu2026timers1,rasul2023lagllama}. Their serving path ignores the overlap between consecutive requests: when a window of
$N$ patches advances, conventional inference re-encodes all $N$ patches even
though $N-1$ are unchanged (Figure~\ref{fig:motivation}a). At context length
8192, TimesFM re-encodes 256 patches to absorb one 32-point patch, limiting
the arrival rate of a batch-one service under strict serving deadlines.

Language-model KV caching appears to remove this redundancy but relies on append-only semantics: the cached prefix never
changes, so each decoding step processes one new
token~\cite{kwon2023pagedattention} (Figure~\ref{fig:motivation}b). 
Prompt and prefix caches reuse state only for a shared, unchanged
prefix~\cite{gim2024promptcache,zheng2024sglang}; eviction policies drop
cached tokens to fit a memory budget, without bounding the deviation this
induces~\cite{zhang2023h2o,liu2023scissorhands,xiao2024streamingllm}.
A sliding window both appends and evicts.
The surviving hidden states were computed while the evicted patch was still
visible, so they differ from the states that full inference produces on the
new window.

\paragraph{Intuition.}
We ask whether cross-window KV reuse can reduce serving latency while keeping
its deviation from full inference explicit.  A rolling cache (Figure~\ref{fig:motivation}c) stores per-layer KV slots in logical patch order, evicts the expired slot, retains the $N-1$ survivors, and encodes only the new patch; a periodic full refresh rebuilds the state.  The leading
encoding work per update falls from
$O(D(Nd^2+N^2d))$ to $O(D(d^2+Nd))$ for a $D$-layer decoder of width $d$;
the realized gain depends on the checkpoint's readout and GPU execution.\looseness=-1

The central design choice is to expose, rather than hide, the approximation.
One shift introduces error through two attention-mediated paths: eviction
changes the context encoded by survivors, and the new patch reads their stale
KV states. We bound the resulting rolling-to-full gap under explicit,
checkpoint-specific perturbation envelopes. Measuring the error online
would require the full state that caching avoids, so the refresh period is
fixed before deployment from either the bound or a measured error budget.

Across nine checkpoints and seven datasets, fixed-period operating
points deliver $1.4\times$--$5.2\times$ speedups with the median
forecast-error change within $6\%$, and within $1\%$ for four
checkpoints.  On the default checkpoint the trade-off can be free:
rolling reuse matches full-recompute accuracy at $5.2\times$--$6.6\times$
lower latency, and a fixed latency budget re-spent on a four-times-longer
window lowers forecast error by $17\%$.  It is not universal: a
per-series search reaches $1.3\times$--$7.4\times$ within a $2\%$ budget,
but the winning configuration differs by series, and one default setting
misses the budget on two datasets. A step-level breakdown
ties the deviation to stale reads repeated at every layer, strongly
attenuated at the output head. These results require checkpoint-specific
and workload-specific refresh policies.

\paragraph{Contributions.}
Our contributions are a protocol and its implementation, a conditional
analysis, and a cross-model, cross-dataset evaluation:
\begin{itemize}[leftmargin=*,itemsep=1pt,topsep=2pt]
  \item We define a refresh-and-reuse protocol aligned with full inference
  and implement it as matched full and rolling paths for nine
  TSFMs; a ring buffer separates persistent context state from readout scratch, and a fixed refresh period caps the cache age
  (Sections~\ref{sec:design} and~\ref{sec:exp-setup}).
  \item We isolate the two attention-mediated error mechanisms, eviction by
  an exact identity and stale reads by a perturbation bound, and show why
  the error appears only beyond the first layer.  We derive a conditional finite-reuse bound that links the
  cache gap to forecast error and shows when longer contexts permit a
  larger analysis-guided reuse age (Section~\ref{sec:analysis}).
  \item We evaluate the trade-off between latency and accuracy, compare with
  segment-reset and initial-token-retaining caches, test sensitivity across checkpoints and datasets, and
  attribute error and time within one update
  (Section~\ref{sec:evaluation}).
\end{itemize}

\section{Rolling KV Cache Design}
\label{sec:design}

\begin{figure*}[t]
\centering
\includegraphics[width=.93\linewidth]{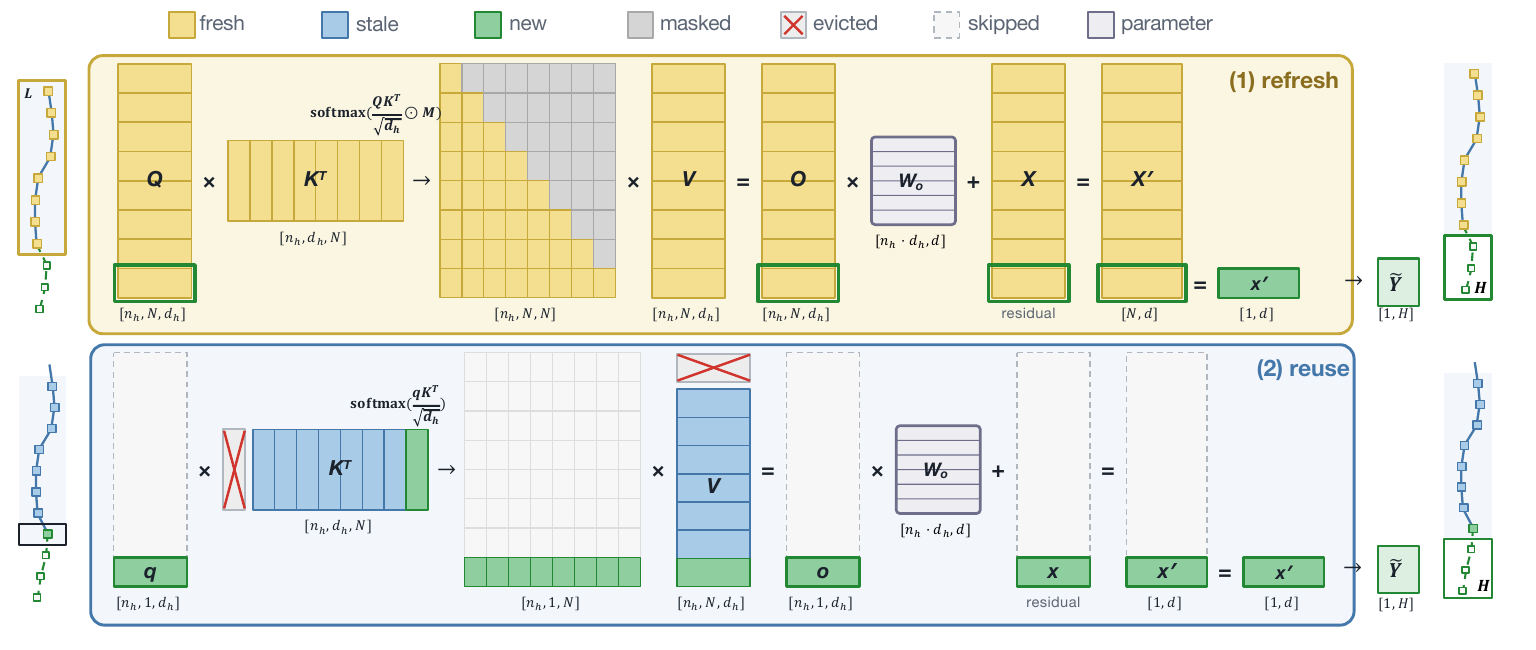}
\caption{One attention layer under the two cache operations
(Section~\ref{sec:design-update}).  Colors mark the provenance of every
tensor slice: fresh (computed in this pass), stale (cached from an earlier
pass), new (the arriving patch), masked, evicted, skipped (never computed),
and parameter.  Panel~(1), a refresh, computes all $N$ rows; panel~(2), a
fast update, computes one.  The side strips show the window sliding by one
patch and the forecast emitted after each operation.}
\Description{A tensor-flow diagram contrasts a full attention-layer refresh
with a one-row rolling update, distinguishing fresh, cached, evicted, masked,
and skipped tensor regions.}
\label{fig:design}
\end{figure*}

Of the three regimes Figure~\ref{fig:motivation} contrasts, this section
develops the third, alternating the operations of Figure~\ref{fig:design}:
a refresh that computes every row of a layer, and a fast update that
computes one.  Throughout, a single stream advances by
one complete patch per request, a setting Sections~\ref{sec:analysis}
and~\ref{sec:evaluation} inherit.

\subsection{Problem and Contract}
\label{sec:design-overview}

\paragraph{The streaming request.}
Fix $P,N\in\mathbb N$ with $N\ge2$, write $x_s\in\mathbb R^m$ for the
observation at raw time $s$, and let the patch clock group $P$ observations
into $U_t=(x_{(t-1)P+1},\ldots,x_{tP})\in\mathbb R^{P\times m}$.  A context
holds $N$ non-overlapping patches and each request advances it by one
complete patch:
\begin{equation}
\begin{aligned}
W_t&=(U_{t-N+1},\ldots,U_t),\quad L=NP,\\
W_{t+1}&=(U_{t-N+2},\ldots,U_{t+1}).
\end{aligned}
\label{eq:window-shift}
\end{equation}
The forecaster then emits a horizon-$H$ prediction.  Full inference encodes
all $N$ patches of $W_t$ through the $D$ Transformer layers, re-encoding
the $N-1$ whose identities did not change.  Patch alignment makes those
identities exact and removes any retokenization mismatch; it does not make
their cached representations valid.

\paragraph{Reference and cache state.}
Our reference runs the checkpoint on $W_t$ from scratch. Both paths share
tokenization, attention, normalization, positions, and the forecast head.
Where an adapter changes a native operation, such as expert dispatch or
sampling, it applies the change to both paths. The measured gap therefore
describes reuse under the stated protocol.

Let $Z_t^F$ contain the reference keys and values for all $N$ patches,
together with normalization and position state and the hidden state used
for readout. The rolling state $\widetilde Z_t$ represents the same logical
window. Both predictions use the same readout,
$Y_t^F=\mathcal G(Z_t^F;W_t)$ and
$\widetilde Y_t=\mathcal G(\widetilde Z_t;W_t)$.
A refresh sets $\widetilde Z_t=Z_t^F$. At age $k$ the cache has processed
$k$ fast updates since the refresh, replacing a fraction $\min(k,N)/N$ of
the window. A fixed period bounds $k$ by $R-1$. A bound on the resulting
forecast deviation also requires the envelopes in
Assumption~\ref{ass:envelopes}.

\subsection{Cache Structure}
\label{sec:design-structure}

Between refreshes the cache holds, for each of the $D$ layers, the key
and value slots of the $N$ cached patches and, when the checkpoint
requires them, running normalization statistics, position state, and the
hidden state that seeds the readout.  Together these quantities form the
rolling state $\widetilde Z_t$ of the contract.

The cache must expose patches
in the logical order used by attention and position transforms. Memory
addresses and shapes also remain fixed because both paths replay a
captured execution for each update
(Section~\ref{sec:exp-setup}).
Re-copying survivors into a contiguous array meets the first but costs an
$O(DNd)$ move per update, the order of the fast update's own arithmetic;
allocating fresh storage per arrival avoids the move but changes addresses,
which graph capture forbids.  Each layer therefore holds a ring buffer of
capacity $N+S_H$, where $S_H$ is the number of tokens a horizon-$H$ readout
generates internally (zero for a direct head and $\lceil H/P\rceil$ for
autoregressive patch rollout). A head pointer maps physical
indices to logical patch order, and eviction advances it without moving
memory.  The buffer maintains the \emph{logical-order invariant}: at every
request boundary it presents exactly the $N$ observed patches of $W_t$ in
logical order, and no scratch token survives a readout, the pointer being
restored after each one; because the invariant hides the physical rotation,
a permutation of memory is never mistaken for approximation error.\looseness=-1

\subsection{Refresh, Fast Update, and Readout}
\label{sec:design-update}

Figure~\ref{fig:design} shows one attention layer, with $n_h$ heads of
width $d_h$, under the two operations that the cache supports.

\paragraph{Refresh.}
A refresh at time $r$ runs full inference on $W_r$.  In every layer the
queries, keys, and values of all $N$ patches are computed, the $N\times N$
score matrix is formed under the causal mask $M$, the attention output is
projected by $W_o$ and added to the residual stream, and the $N$ fresh rows
feed the next layer.  The ring buffer is repopulated, and normalization and
position state are rebuilt, so a refresh restarts the rolling path from a
state identical to full inference.  It is also the only operation whose
attention cost grows quadratically in $N$.

\paragraph{Fast update.}
A fast update processes one arriving patch $U_{t+1}$ in four steps, all
visible in panel~(2) of Figure~\ref{fig:design}.  (i)~\emph{Evict} the key
and value slots of the oldest logical patch by advancing the head pointer;
this is the crossed-out column.  (ii)~\emph{Retain} the $N-1$ survivor
slots as stored; their rows of scores, outputs, projection, and residual
are the dashed, skipped regions.  (iii)~\emph{Encode} only the new patch
through all $D$ layers: its single query row $q$ scores against the $N-1$
cached keys and its own fresh key, the resulting $1\times N$ attention
row weights the corresponding values, and projection and residual apply
to that one row.  (iv)~\emph{Read out} through the program shared with
the full path.  Steps (i)--(iii) give the
\emph{no-re-encode invariant}: a fast update passes no survivor through the
Transformer again, so a survivor's cached state is carried forward
unchanged, up to the position remap below.\looseness=-1

\paragraph{Readout.}
Both operations end in the same readout, which gathers the last row of the
final layer output, namely $e_N$ after a refresh or the single fresh row
after a fast update, and maps it to the forecast $\widehat Y$. Patches generated
to reach a horizon longer than one output step occupy scratch slots and
are rolled back before the next request, so cache age counts observed patch
shifts rather than stages internal to forecast generation.

\paragraph{Alignment rule 1: position.}
Two quantities must be aligned rather than merely copied, because the
no-re-encode invariant preserves a survivor's state but not its meaning.  A
checkpoint whose positions increase monotonically with the global patch
identity needs no adjustment: a survivor keeps the position it was encoded
at.  With relative positions such as RoPE, a survivor's key sits at a
position that shifts by one patch per update.  The rule is either to store
keys after the position transform and remap the $N-1$ survivor keys every
update, or to keep global positions increasing where a fresh window would
renumber. The adapter declares its position convention. Timer, Timer-S1,
and Sundial remap survivor keys in the checkpoint sweep
(Section~\ref{sec:exp-setup}).

\paragraph{Aligning normalization.}
Patch-local preprocessing gives a surviving patch the same input under
both paths. With window-dependent preprocessing, a refresh recomputes the
statistics and initializes the rolling state. Subsequent updates follow
the checkpoint's normalization rule. For example, rolling TimesFM-3.0
updates its running statistics with each new patch and keeps its
detrending line until the next refresh. A fresh full pass computes the
corresponding quantities from its current window. Differences in these
states can affect the forecast before the first stale attention read
(Section~\ref{sec:exp-time}).

\paragraph{Cost.}
Count multiply-accumulate operations in the projections and the score and
value products, ignoring elementwise work.  Under that model a refresh
costs $\Theta(D(Nd^2+N^2d))$ for $D$ dense layers of width $d$, and a fast
update $\Theta(D(d^2+Nd))$: the $N\times N$ score matrix of panel~(1)
becomes the single $1\times N$ row of panel~(2), and the $N$ projections
become one.  Their quotient is the encoding ratio
\begin{equation}
c_N^{\mathrm{enc}}
=\frac{D(d^2+Nd)}{D(Nd^2+N^2d)}=\frac1N ,
\label{eq:cost-ratio}
\end{equation}
and persistent storage is $O(DNd)$ plus $O(DS_Hd)$ of scratch.  This is an
idealized floor on the ratio, and $N$ the matching ceiling on
the speedup, not a forecast of either: a readout common to both paths is
charged to both, and measured step latency keeps the realized ratio $c_N$
far above $1/N$: 0.13 rather than 0.004 for TimesFM-3.0 at $N=256$
(Sections~\ref{sec:exp-time} and~\ref{sec:exp-models}). The
realized ratio is a property of the checkpoint together with its context
length, horizon, batch size, precision, and execution path, measured per
configuration rather than derived.\looseness=-1

\subsection{Choosing the Refresh Period}
\label{sec:design-control}

Refreshing at every step keeps the cache exact but forfeits all savings;
never refreshing maximizes reuse but leaves staleness unchecked.  We use
$R$ for the \emph{refresh period} throughout: one refresh followed by $R-1$
fast updates, so the cache age $k$ ranges over $0,\ldots,R-1$.  Writing
$C_{\mathrm{refresh}}$ and $C_{\mathrm{reuse}}$ for the measured costs of
the two operations including readout, a cycle's average cost and the
speedup it buys are
\begin{align}
\overline C(R)=\frac{C_{\mathrm{refresh}}+(R-1)C_{\mathrm{reuse}}}{R}
\label{eq:cycle-cost}\\
S_N(R)=\frac{C_{\mathrm{refresh}}}{\overline C(R)}=\frac{R}{1+(R-1)c_N} 
\label{eq:avg-cost}
\end{align}
where $c_N$ is the realized ratio, measured per configuration.  Always
refreshing ($R=1$) recovers the full-inference baseline, and whenever
$c_N<1$ the speedup rises with $R$ toward $1/c_N$, the never-refresh
speedup.  The saving therefore saturates but never reverses: the limit on
$R$ must come from error.

The reuse error is not observable online: evaluating it would require the
very full-inference state the cache avoids computing, so the design bounds
staleness rather than detecting it, by fixing $R$ ahead of time.  A deployment may set $R$ from the analysis-guided reuse age of
Section~\ref{sec:analysis} when the envelopes of
Assumption~\ref{ass:envelopes} have been calibrated, or from a measured
error budget on held-out data.  For a specified history length $L$, the chosen $R$ fixes the maximum
age before the stream starts.

\section{Bounded-Staleness Analysis}
\label{sec:analysis}

The context length $L=NP$ determines both the work saved by a fast update
and the attention mass that an evicted patch may carry.  The cache age $k$
determines how many approximate updates have occurred since a refresh; a
fixed refresh period $R$ permits ages $0,\ldots,R-1$.  We first isolate the
error injected by one shift, then bound its propagation within a refresh
cycle, and finally relate the bound and the cost to context length.  The
analysis is conditional: it identifies quantities that a checkpoint must
bound or calibrate, rather than claiming a universal guarantee for all
Transformers.

\paragraph{Conventions.}
Inference is deterministic, or randomness is coupled between the two paths.
Both paths use the same readout
$\mathcal G$ from the two states of Section~\ref{sec:design-overview}, and
by the logical-order invariant both are indexed in logical patch order.  A
state difference $\zeta$ has one component $\zeta_i$ per causal position
$i=1,\ldots,N$, oldest to newest; $\zeta_i$ stacks the keys and values of
slot $i$ across the $D$ layers, and $\zeta_N$ additionally carries any
normalization, position, and readout-seed state.  We measure
\[
\|\zeta\|:=\max\Bigl\{\|\zeta_N\|,\;
\frac1{N-1}\sum_{i=1}^{N-1}\|\zeta_i\|\Bigr\},
\]
the larger of the newest-slot error and the survivor-averaged error.  This norm averages survivor error while preserving the newest slot.
In particular, a few early survivors may retain $\Theta(1)$ error even
when their share of the window vanishes.  Keeping the newest slot
un-averaged matches the readout, which reads that slot: under a fully
averaged norm, a readout that selects the newest row would have Lipschitz
constant $\Omega(N)$, and a vanishing averaged state error would say
nothing about the output.  Outputs use $\|\cdot\|_p$, $1\le p\le\infty$.
Let $e_t:=\|\widetilde Z_t-Z_t^F\|$.  We assume an exact refresh,
$\widetilde Z_r=Z_r^F$, as validated numerically in
Section~\ref{sec:exp-setup}.  The bounds are relative to the
protocol-aligned full path: a deliberate semantic change, such as
cycle-frozen normalization, is reported separately from cache staleness,
and a discrete branch change enters the envelopes of
Section~\ref{sec:one-cycle} as an additive jump term.\looseness=-1

\subsection{One Shift, Any Context}
\label{sec:one-shift}

Suppose the cache was refreshed at time $t$ and one fast update processes
$U_{t+1}$.  A survivor cannot attend to the appended patch, which lies to
its right, but may already encode the evicted patch that lay to its left.
The new patch sees the same logical support in both paths, while rolling
supplies survivor K/V from the previous window. The resulting sequence is
\[
\begin{aligned}
\text{eviction}
&\longrightarrow \text{survivor hidden-state shift}\\
&\longrightarrow \text{stale deep K/V}
\longrightarrow \text{new-patch and readout shift}.
\end{aligned}
\]
With the alignment rules of Section~\ref{sec:design-update}, layer-0 inputs
are identical and this pathway is generated inside attention.

\paragraph{Eviction changes survivor context.}
For one head and survivor query, freeze the effective Q/K/V and write
$A_{\mathrm{old}}=p_ev_e+\sum_{i\in\mathcal R}\alpha_iv_i$, where $e$ is
the evicted patch, $p_e=\alpha_e<1$, and $\mathcal R$ is the nonempty
retained support.  Renormalizing attention over $\mathcal R$ gives
$A_{\mathrm{keep}}=\sum_{i\in\mathcal R}\alpha_iv_i/(1-p_e)$.

\begin{lemma}[Eviction identity]
\label{lem:eviction}
The change caused solely by deleting $e$ is
\[
A_{\mathrm{keep}}-A_{\mathrm{old}}
=p_e(A_{\mathrm{keep}}-v_e).
\]
Consequently, if $\|v_i\|\le V$ on the relevant state domain, then
$\|A_{\mathrm{keep}}-A_{\mathrm{old}}\|\le2Vp_e$.
\end{lemma}

\begin{proof}
Substitute $A_{\mathrm{old}}=p_ev_e+(1-p_e)A_{\mathrm{keep}}$ and use that
$A_{\mathrm{keep}}$ is a convex combination of bounded values.
\end{proof}

The local defect is the product of the attention mass assigned to the
evicted patch and its value contrast with the retained aggregate.
Temporal distance is not the governing quantity, and causality does not
force either factor to be small; the product can also vanish, for example
when $p_e=0$.

\paragraph{The new patch reads stale K/V.}
The new patch has the same logical support in rolling and full inference,
but the keys and values it reads differ after each eviction.

\begin{lemma}[Stale read]
\label{lem:stale-read}
Let $A(\widehat q,\widehat K,V)=\sum_i\operatorname{softmax}(s)_iv_i$
with logits $s_i=c_{\mathrm{att}}\widehat q^\top\widehat k_i+b_i$, where
the hatted vectors are the effective quantities that enter the logits.
Suppose two aligned states satisfy
$\|\widehat q'-\widehat q\|\le\epsilon_Q$,
$\max_i\|\widehat k_i'-\widehat k_i\|\le\epsilon_K$,
$\max_i\|v_i'-v_i\|\le\epsilon_V$, and
$\max_i|b_i'-b_i|\le\epsilon_b$, with $\|\widehat q\|\le Q$,
$\max_i\|\widehat k_i'\|\le B_{\mathrm{key}}$, and $\max_i\|v_i\|\le V$.
Then
\begin{equation}
\begin{aligned}
\|A(\widehat q',\widehat K',V')-A(\widehat q,\widehat K,V)\|
&\le\epsilon_V+2V\epsilon_s,\\
\epsilon_s&:=c_{\mathrm{att}}(B_{\mathrm{key}}\epsilon_Q+Q\epsilon_K)
+\epsilon_b.
\end{aligned}
\label{eq:stale-kv-bound}
\end{equation}
\end{lemma}

\begin{proof}
Each logit moves by at most $\epsilon_s$.  Apply
$\|\operatorname{softmax}(s')-\operatorname{softmax}(s)\|_1
\le2\|s'-s\|_\infty$ and separate value from weight perturbations.
\end{proof}

\paragraph{Where a defect can first appear.}

\begin{proposition}[Exact at depth one; first possible defect at depth two]
\label{prop:depth}
Suppose attention is the only cross-token operation, the remaining block
maps (head concatenation, output projection, residual, normalization,
feed-forward) are token-wise and Lipschitz with constant $L_{\mathrm{blk}}$
on the relevant domain, and the layer-0 survivor K/V, the new-patch input,
positions, normalization, mask, and support are aligned, with no
approximate rollout.  Then (i) for a one-layer decoder whose readout reads
only the new patch, the rolling and full outputs coincide; and (ii) for
$D\ge2$ layers, numbering layers from 0, the earliest point where the two
paths can differ is a survivor's hidden state after layer 0, whose shift is
at most $L_{\mathrm{blk}}$ times the sum over heads of the eviction terms
of Lemma~\ref{lem:eviction}, and may be zero.  A nonzero shift can change the
keys or values that the survivor emits to layer 1, and the new patch is
then perturbed by at most the stale-read bound of
Lemma~\ref{lem:stale-read}. The rolling-to-full difference therefore cannot
reach the new patch before layer 1, the second layer, and need not occur
at all.
\end{proposition}

\begin{proof}
At layer 0 the new patch reads exact K/V, so a one-layer readout is exact.
A survivor's layer-0 attention output changes per head by at most the
eviction term; the token-wise block maps carry the concatenated change to
its hidden state after layer 0 with gain at most $L_{\mathrm{blk}}$, and
to its layer-1 K/V.  Lemma~\ref{lem:stale-read} bounds the effect on the new
patch; the composition repeats through depth.
\end{proof}

Combining the two mechanisms at the state level, start from the exact
state $Z_t^F$ and define the base state and the one-step defect
\[
Z_{t+1}^{\mathrm{base}}
:=\operatorname{Update}(Z_t^F,U_{t+1}),
\qquad
\beta_{t+1}
:=\|Z_{t+1}^{\mathrm{base}}-Z_{t+1}^F\|.
\]
The defect $\beta_{t+1}$ contains only error injected by this shift, not
error inherited from earlier states: the eviction mass-contrast product
and its propagation through stale reads.  Because the no-re-encode invariant
leaves survivor slots untouched, recomputing the new patch does not remove
it.  Section~\ref{sec:kv-diagnostic} measures this mechanism.

\paragraph{The context axis.}
Attention mass is normalized over the visible slots, so the two
mechanisms are where $N$ enters.  Causality alone does not make $p_e$
small; the absence of attention concentration controls this mass instead.

\begin{proposition}[Context dilution]
\label{prop:dilution}
Suppose the effective logits are uniformly bounded,
$|s_i|\le B_{\mathrm{logit}}$, over all layers, heads, and visible slots,
and abbreviate $b_{\mathrm e}:=e^{2B_{\mathrm{logit}}}$.  Then:
(i) a query with $n$ visible slots assigns each of them at most
$b_{\mathrm e}/n$ attention mass, the survivor at causal position $i$
places $p_e\le b_{\mathrm e}/i$ on the evicted patch, and the
survivor-averaged first-layer shift satisfies
\[
\frac1{N-1}\sum_{i=2}^{N}
\bigl\|A_{\mathrm{keep}}^{(i)}-A_{\mathrm{old}}^{(i)}\bigr\|
\le\frac1{N-1}\sum_{i=2}^{N}\frac{2Vb_{\mathrm e}}{i}
\le\frac{2Vb_{\mathrm e}\ln N}{N-1};
\]
(ii) an attention read with an exact query over $n$ slots whose keys and
values are stale by $\delta_i^K,\delta_i^V$ is perturbed by at most
$b_{\mathrm e}\bigl(\overline{\delta^V}
+2Vc_{\mathrm{att}}Q\,\overline{\delta^K}\bigr)$, where the bars denote
averages over the visible slots: stale slots enter through their average,
not their maximum.
\end{proposition}

\begin{proof}
(i) Bounded logits give every softmax weight at most
$b_{\mathrm e}/n$; the survivor at position $i$ sees $i$ slots; apply
Lemma~\ref{lem:eviction} and sum the harmonic series.  (ii) Split the read
as in Lemma~\ref{lem:stale-read}.  The value part is at most
$\sum_ip_i'\|\delta_i^V\|\le(b_{\mathrm e}/n)\sum_i\|\delta_i^V\|$; the
weight part is at most $V\|p'-p\|_1$, and the mean-value form of the
softmax Jacobian with weights bounded by $b_{\mathrm e}/n$ gives
$\|p'-p\|_1\le(2b_{\mathrm e}/n)\sum_i|s_i'-s_i|$ with
$|s_i'-s_i|\le c_{\mathrm{att}}Q\|\delta_i^K\|$.
\end{proof}

Part~(i) controls the survivor component at the first
layer, and part~(ii), applied to the new patch's first stale read, shows
that the newest component inherits the survivors' \emph{average}
staleness, so both components dilute at the same
$\ln N/N$ rate where staleness first enters.  Neither statement composes
itself through depth: that would require checkpoint-specific Lipschitz
control of every block map, which we do not carry out.
Lemmas~\ref{lem:eviction}--\ref{lem:stale-read} and
Propositions~\ref{prop:depth}--\ref{prop:dilution} are therefore
diagnostics: they say what the one-step defect is made of and how it can
scale, the cycle analysis below depends on them for interpretation only,
and the defect itself enters as a measured or assumed envelope.  The
bounded-logit premise is substantive.  Attention sinks can retain
$\Theta(1)$ mass on the earliest token~\cite{xiao2024streamingllm}, exactly
the token that rolling reuse evicts.  In that case, no context-dilution
claim follows.

One shift injects $\beta$; cache age determines how that defect propagates.

\subsection{One Cycle: Bounded Staleness}
\label{sec:one-cycle}

Fix $N$ and a refresh time $r$.  Each update carries the newly injected
defect $\beta$ and transforms error inherited from the previous rolling
state.  We bound both effects on a tube of radius $\rho$ around the full
trajectory, chosen before observing the rolling trajectory.

\begin{assumption}[Envelopes at context $N$]
\label{ass:envelopes}
There are $\rho>0$ and finite
$\bar\beta_N,\bar\gamma_N,\bar\jmath_N,L_{G,N}\ge0$,
depending on $\rho$, such that for every deployment time $t$ and all states
$Z,Z'$ with $\|Z-Z_t^F\|\le \rho$ and $\|Z'-Z_t^F\|\le \rho$,
\begin{align}
\|\operatorname{Update}(Z_t^F,U_{t+1})-Z_{t+1}^F\|
&\le\bar\beta_N,\label{eq:beta-envelope}\\
\|\operatorname{Update}(Z,U_{t+1})
-\operatorname{Update}(Z_t^F,U_{t+1})\|
&\le\bar\gamma_N\|Z-Z_t^F\|+\bar\jmath_N,\label{eq:prop-envelope}\\
\|\mathcal G(Z;W_t)-\mathcal G(Z';W_t)\|_p
&\le L_{G,N}\|Z-Z'\|.\label{eq:readout-envelope}
\end{align}
\end{assumption}

Here $\bar\beta_N$ bounds the defect one shift injects from an exact
state, including any branch switch the shift itself causes.
$\bar\gamma_N$ bounds the continuous propagation of inherited error, and
$\bar\jmath_N$ bounds the additive jump when inherited error flips a
discrete branch: near an expert-routing boundary an arbitrarily small
state difference can change the selected experts by a finite amount, so no
finite $\bar\gamma_N$ alone could hold there.  A locally Lipschitz dense update permits $\bar\jmath_N=0$. In a routed
model, the same choice requires control of routing changes.
$L_{G,N}$ bounds readout sensitivity. For a fixed Lipschitz head on the
newest slot, the mixed norm introduces no extra factor of $N$.

\begin{theorem}[Finite-reuse bound]
\label{thm:rolling-bound}
Under Assumption~\ref{ass:envelopes} with an exact refresh at time $r$,
write $\bar b_N:=\bar\beta_N+\bar\jmath_N$ and define the majorant
\begin{equation}
E_k(N):=\bar b_N\sum_{i=0}^{k-1}\bar\gamma_N^{\,i},
\qquad E_0(N)=0.
\label{eq:majorant}
\end{equation}
For a candidate maximum cache age $A$, if $E_A(N)\le \rho$, then for every
$0\le k\le A$ the rolling state satisfies $e_{r+k}\le E_k(N)\le \rho$, and
\[
\|\widetilde Y_{r+k}-Y_{r+k}^{F}\|_p
\le\mathcal B_k(N):=L_{G,N}E_k(N).
\]
\end{theorem}

\begin{proof}
$E_k$ is nondecreasing, so $E_k\le E_A\le \rho$.  Starting from $e_r=0$,
add and subtract $Z^{\mathrm{base}}_{r+k+1}$ and apply
\eqref{eq:beta-envelope}--\eqref{eq:prop-envelope} to obtain
$e_{r+k+1}\le\bar\gamma_NE_k+\bar b_N=E_{k+1}$.  Induction gives the
state bound; \eqref{eq:readout-envelope} gives the output bound.
\end{proof}

The test $E_A(N)\le \rho$ uses only the envelopes, not the rolling
trajectory, so it does not assume the property it establishes.  A refresh
resets the majorant to zero.

\begin{corollary}[From cache gap to forecast error]
\label{cor:forecast}
For the same target $Y^{\mathrm{true}}$, under the conditions of
Theorem~\ref{thm:rolling-bound},
\[
\|\widetilde Y_{r+k}-Y_{r+k}^{\mathrm{true}}\|_p
\le\|Y_{r+k}^{F}-Y_{r+k}^{\mathrm{true}}\|_p+\mathcal B_k(N).
\]
For any dataset with positive reference MAE, $|D_m|\le G_m$,
where $G_m$ is the forecast gap from full inference and $D_m$ is the change
in forecast error, both normalized by the full-inference error on that dataset.
\end{corollary}

\begin{proof}
The first claim is the triangle inequality; the second follows from the
pointwise bound $\bigl||a-y|-|b-y|\bigr|\le|a-b|$, averaged and divided by
$\operatorname{MAE}(\widehat Y_1,Y)$; no envelope is used.
\end{proof}

For the normalized MAE statement the denominator
$\operatorname{MAE}(Y^F,Y)$ must be positive. A calibration segment can
supply that denominator when converting an absolute output budget to a
relative one. The MSE results below are measured against observations.
Extending an output-gap bound to squared loss also requires bounded
residuals.

\begin{remark}[Majorant regimes]
\label{rem:shape}
Equation~\eqref{eq:majorant} has three regimes: $E_k$ saturates at
$\bar b_N/(1-\bar\gamma_N)$ if $\bar\gamma_N<1$, equals $k\bar b_N$
if $\bar\gamma_N=1$, and grows geometrically if $\bar\gamma_N>1$.
Verbatim survivor reuse generally prevents a worst-case contraction
because survivor errors are copied into the next state; an envelope may
therefore require $\bar\gamma_N\ge1$. The empirical saturation in
Section~\ref{sec:exp-time} describes realized trajectories and does not
establish a contractive worst-case envelope over the admissible state tube.
\end{remark}

\begin{definition}[Analysis-guided reuse age at context $N$]
\label{def:kstar}
For a cache-error budget $\varepsilon>0$ and a finite candidate set
$\mathcal A\subset\mathbb N_{>0}$,
\[
A_N^\star(\varepsilon)
:=\max\{A\in\mathcal A:\ E_A(N)\le \rho,\ \mathcal B_A(N)\le\varepsilon\},
\]
with $A_N^\star(\varepsilon):=0$ if no candidate qualifies.
\end{definition}

Because $E_k$ and $\mathcal B_k$ are nondecreasing in $k$, the bound holds
at every age up to $A_N^\star$, and choosing the period
$R=A_N^\star+1$ makes the schedule analysis-guided.  Computing $A_N^\star$ requires envelopes that hold over the
whole tube and every deployment time; estimating
$\bar\beta_N,\bar\gamma_N,\bar\jmath_N,L_{G,N}$ from sampled trajectories
yields calibrated values without a worst-case guarantee, and an empty
feasible set means only that the chosen envelopes justify no candidate.
Section~\ref{sec:evaluation} accordingly sets $R$ by sweeps.

\subsection{When Longer Context Helps}
\label{sec:long-context}

Fix the checkpoint, patch length, and readout, and vary $N$.  Longer
context changes both the fraction of work saved by reuse and the defect
injected by an eviction.

\paragraph{Cost.}
The encoding ratio $c_N^{\mathrm{enc}}=1/N$ of
Equation~\eqref{eq:cost-ratio} decreases in $N$: a fast update encodes a
single token row, so its arithmetic grows linearly in $N$ while a
refresh grows quadratically.  Whenever the realized ratio $c_N$ inherits
this decrease, the never-refresh ceiling $1/c_N$ of
Equation~\eqref{eq:avg-cost} rises with context;
Section~\ref{sec:exp-models} compares realized speedups across checkpoints.

\paragraph{Turnover.}
For a maximum age $A=R-1$, Theorem~\ref{thm:rolling-bound} gives
$\mathcal B_A(N)\le
L_{G,N}\,A\max\{1,\bar\gamma_N^{\,A-1}\}\,\bar b_N$.
If $\bar\gamma_N\le1+a/N$ and $\bar b_N=O(\ln N/N)$, the right-hand
side is, up to the logarithm and bounded readout sensitivity, governed by
the age-to-window ratio $A/N$, which for $A\le N$ is the turnover of
Section~\ref{sec:design-overview}: the fraction of the window replaced
since the last refresh.  This is a conditional explanation, not an identity that the
measurements must obey.

\paragraph{Scaling.}
The long-context implication is deliberately a corollary rather than a new
mechanism: it repackages Theorem~\ref{thm:rolling-bound} under premises
about how the envelopes move with $N$.  Proposition~\ref{prop:dilution}
supports those premises at the first stale layer; their deep versions are
measured or assumed per checkpoint.

\begin{corollary}[Long-context trade-off]
\label{cor:context}
Fix $\varepsilon>0$ and a finite candidate set
$\mathcal A\subset\mathbb N_{>0}$.  Suppose there are $N_0$, $\bar\rho>0$,
and finite positive upper bounds $\Gamma,\Lambda$ such that for every $N\ge N_0$
Assumption~\ref{ass:envelopes} holds at radius $\bar \rho$ with
$\bar\gamma_N\le\Gamma$ and $L_{G,N}\le\Lambda$, and
$\bar b_N=\bar\beta_N+\bar\jmath_N$ is nonincreasing in $N$.  Let
$\widehat E_A(N):=A\max\{1,\Gamma^{A-1}\}\,\bar b_N$ and
\[
\widehat A_N(\varepsilon)
:=\max\{A\in\mathcal A:\ \widehat E_A(N)\le\bar \rho,\
\Lambda\widehat E_A(N)\le\varepsilon\},
\]
with $\widehat A_N(\varepsilon):=0$ if no candidate qualifies.  Then:
(i) for each $A$ with $\widehat E_A(N)\le\bar \rho$,
$\max_{0\le k\le A}\|\widetilde Y_{r+k}-Y_{r+k}^F\|_p
\le\Lambda\widehat E_A(N)$, which is nonincreasing in $N$ and tends to
zero if $\bar b_N\to0$;
(ii) $\widehat A_N(\varepsilon)$ is nondecreasing in $N$, and if
$\bar b_N\to0$ it equals $\max\mathcal A$ for all sufficiently large $N$;
(iii) if additionally $0<c_N\le1$ and $c_N$ is nonincreasing in $N$, the
speedup $S_N(\widehat A_N(\varepsilon)+1)$ of
Equation~\eqref{eq:avg-cost} is nondecreasing in $N$.
If moreover $\bar b_N\le C_\beta\ln N/N$ for a constant $C_\beta>0$ and
$\Gamma\le1$, then $\widehat A_N(\varepsilon)$ is at least the largest
candidate in $\mathcal A$ not exceeding
$\bigl\lfloor\min\{\bar \rho,\varepsilon/\Lambda\}\,
N/(C_\beta\ln N)\bigr\rfloor$.
\end{corollary}

\begin{proof}
$E_A(N)\le\widehat E_A(N)$, so Theorem~\ref{thm:rolling-bound} applies
whenever $\widehat E_A(N)\le\bar \rho$, giving (i); monotonicity in $N$ is
inherited from $\bar b_N$.  (ii) Both constraints relax as $N$ grows, so
the feasible subset of the finite set $\mathcal A$ grows, and
$\bar b_N\to0$ eventually admits every candidate.  (iii)
$S_N(R)=R/(1+(R-1)c_N)$ has increments of sign $1-c_N\ge0$ in $R$ and is
nonincreasing in $c_N$; combine with (ii).  For the last claim,
$\Gamma\le1$ gives $\widehat E_A(N)=A\bar b_N$, and both constraints hold
for every age up to the stated floor, in particular for every candidate in
$\mathcal A$ not exceeding it.
\end{proof}

\paragraph{Scope.}
The corollary needs the \emph{deep} combined envelope to shrink, a premise
the first-layer result in Proposition~\ref{prop:dilution} does not
establish for any evaluated checkpoint.  Attention concentration or
positional extrapolation may keep $\bar\beta_N$ away from zero, and for a
routed checkpoint the jump envelope $\bar\jmath_N$ has no reason to
shrink with context, so $\bar b_N\to0$ effectively restricts the
statement to dense checkpoints or to routed ones with a margin.  A
semantic change is also unaffected by context.  Finally, the result
concerns fidelity to full inference, not the full model's forecast
accuracy, and common readout work can cap the benefit of infrequent refresh.

\section{Experimental Evaluation}
\label{sec:evaluation}

We measure the cost of reuse at fixed history, the additional history a
latency budget can buy, and the resulting change in forecasts. The
nine-checkpoint study compares rolling with full recomputation. The
cache-policy study evaluates two finite-capacity alternatives on TimesFM-3.0.

\subsection{Experimental Setup}
\label{sec:exp-setup}

\paragraph{Models and online protocol.}
Table~\ref{tab:model-setup} gives patch length $P$, forecast horizon $H$,
and maximum tested context $L$ for nine pretrained checkpoints. Each
request advances one patch. Timer, Timer-S1, and Sundial remap
post-rotary survivor keys. Both paths use fixed-shape expert dispatch
for TimeMoE and Timer-S1, explicit attention for Timer-XL, and coupled
antithetic noise for Sundial. TimesFM-3.0, our default, returns the
median of nine quantiles. Its rolling updates advance the normalization
statistics and keep the detrending line fitted at the last refresh.

\begin{table}[t]
\caption{Model configurations.}
\label{tab:model-setup}
\centering
\small
\setlength{\tabcolsep}{3pt}
\begin{tabular}{@{}lrrrrrl@{}}
\toprule
Model & $P$ & $H$ & $\max(L)$ & Updates & Tokens & Precision \\
\midrule
TimesFM-3.0~\cite{das2024timesfm} & 32 & 64 & 16384 & 64 & 512 & FP32 \\
TimesFM-2.5~\cite{das2024timesfm} & 32 & 64 & 16384 & 64 & 512 & FP32 \\
TimeMoE~\cite{shi2025timemoe} & 1 & 64 & 8192 & 64 & 8192 & BF16 \\
Timer~\cite{liu2024timer} & 96 & 96 & 2880 & 48 & 30 & FP32 \\
Timer-S1~\cite{liu2026timers1} & 16 & 32 & 11520 & 64 & 720 & BF16 \\
Sundial~\cite{liu2025sundial} & 16 & 96 & 2880 & 64 & 180 & BF16/FP32 \\
Toto-2.0~\cite{khwaja2026toto2} & 32 & 32 & 8192 & 64 & 256 & BF16 \\
Timer-XL~\cite{liu2025timerxl} & 96 & 96 & 24576 & 32 & 256 & FP32 \\
Lag-Llama~\cite{rasul2023lagllama} & 1 & 1 & 4096 & 128 & 4096 & FP32 \\
\bottomrule
\end{tabular}
\end{table}

\paragraph{Datasets.}
We use ETTh1, ETTh2, ETTm1, ETTm2 (17,420 hourly or 69,680 15-minute
observations; introduced with Informer~\cite{zhou2021informer}), Weather
(52,696 10-minute observations), and Electricity and Traffic (26,304 and
17,544 hourly observations). 
The full and rolling paths see identical inputs in every experiment.
Unless stated otherwise, Weather is the default dataset.
The separate cache-policy comparison in Section~\ref{sec:exp-append}
adds Solar and PEMS03/04/08 and evaluates every real channel in all
eleven datasets; it does not extend the nine-checkpoint sweep.

\paragraph{Context-refresh sweep.}
Section~\ref{sec:exp-context-refresh} sweeps the raw history length $L$ and
the refresh period $R$ on TimesFM-3.0. The grid is
$L\in\{512,\allowbreak 1024,\allowbreak 2048,\allowbreak 4096,\allowbreak 8192,\allowbreak 16384\}$ and
$R\in\{1,\allowbreak 2,\allowbreak 3,\allowbreak 4,\allowbreak 6,\allowbreak 8,\allowbreak 12,\allowbreak 16,\allowbreak 24,\allowbreak 32,\allowbreak 48,\allowbreak 64\}$;
$L=1024$ and $4096$ use only $R\in\{1,4,16,64\}$. Each configuration is
evaluated on five windows drawn with fixed seeds from the last 30\% of each
series and shared across the grid, so changing $L$ or $R$ never changes the
evaluated observations.
Each window serves 64 one-patch updates. We score the first 32 steps of each
64-step forecast, corresponding to the observations received before the next
request, average over updates, and report the median across windows.\looseness=-1

\paragraph{Metrics.}
Speedup is the ratio of mean full-update time to mean rolling-update
time at a common $L$. It includes periodic refreshes. For the default
context sweep we score the first 32 of 64 forecast points in raw units.
For the checkpoint comparison, we use the first 32 forecasts where
available and the native horizon otherwise. For each dataset, we report
the paired relative change
$\Delta\mathrm{MSE}=(\mathrm{MSE}_R-\mathrm{MSE}_1)/\mathrm{MSE}_1$.
We aggregate within each dataset and take the median across datasets for
each checkpoint. The per-series budget study uses the most accurate
full-recompute context on that series as its reference.
Section~\ref{sec:exp-append} scores all 64 forecast points and compares
timings under the cache policies defined there.

\paragraph{Hardware and measurement.}
Unless stated otherwise, experiments run at batch size one on 40 GB NVIDIA
A100 GPUs, with every rolling/full pair executed on the same device. The shared
environment uses PyTorch 2.5.1+cu121 and Transformers 4.45.2; Toto 2.0 and
Lag-Llama use isolated environments for their official dependencies.
The full and rolling paths use the same execution mode; we warm up before
timing and include the required synchronization.\looseness=-1

\paragraph{Numerical validation.}
We check the adapted full path against the upstream decoder, graph replay
against eager execution, and a refresh after reuse against a fresh engine.
For TimesFM-3.0 the maximum numerical differences are
$9.20\times10^{-7}$ for the upstream decoder comparison and
$7.82\times10^{-7}$ for append-only growth versus full prefill.
Graph replay and the post-reuse refresh both match their respective
references bitwise. The implementation and experiment harness are linked on the first page.

\subsection{Trade-off Analysis}
\label{sec:exp-context-refresh}
\label{sec:exp-online}

On Weather we vary $L$ and $R$ for TimesFM-3.0.

\begin{figure}[t]
\centering
\includegraphics[width=.9\linewidth]{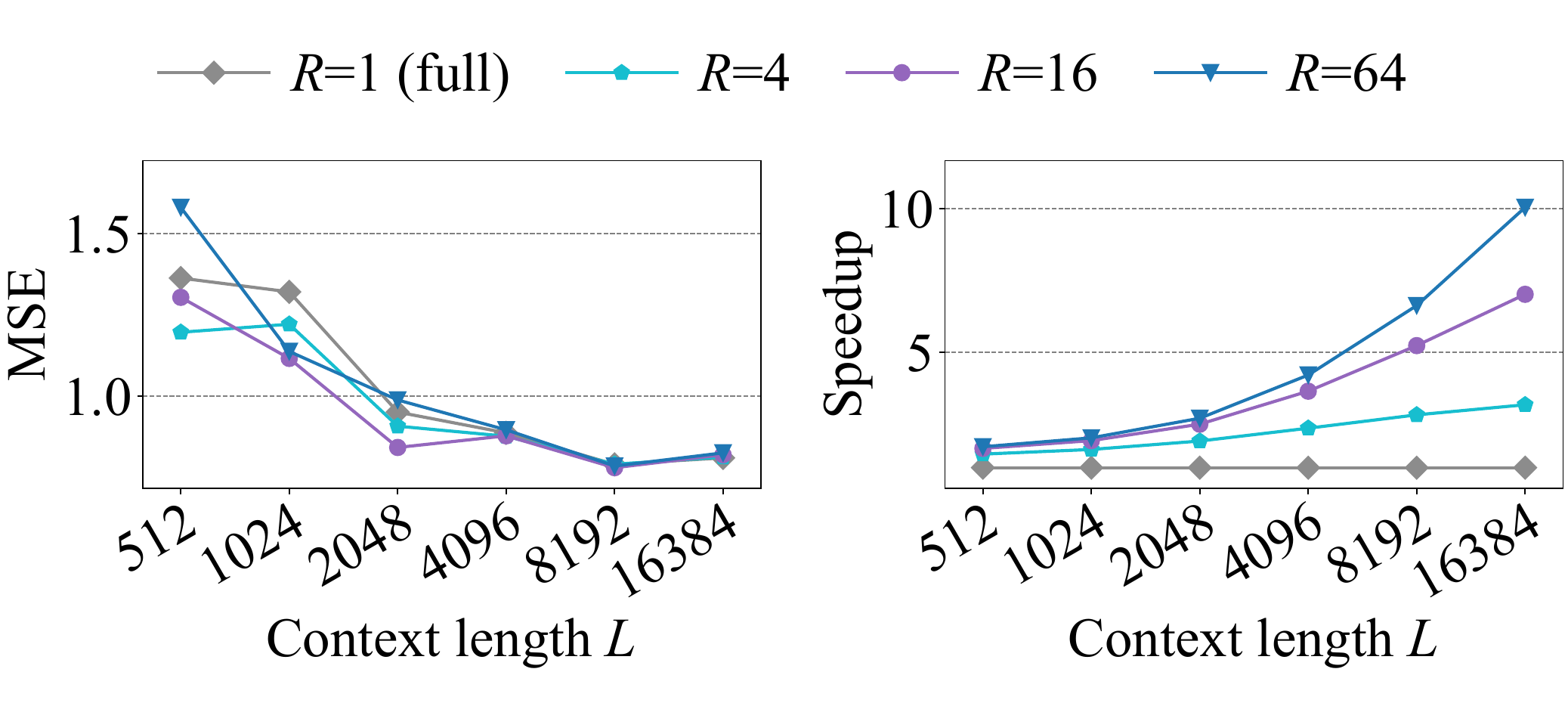}
\caption{$\mathrm{MSE}$ and speedup by varying context length $L$ and refresh
period $R$.}
\Description{Two line charts show forecast MSE and speedup versus context
length for four refresh periods.}
\label{fig:exp-weather-kl}
\end{figure}

\begin{figure}[t]
\centering
\includegraphics[width=.84\linewidth,trim=0 34 0 34,clip]{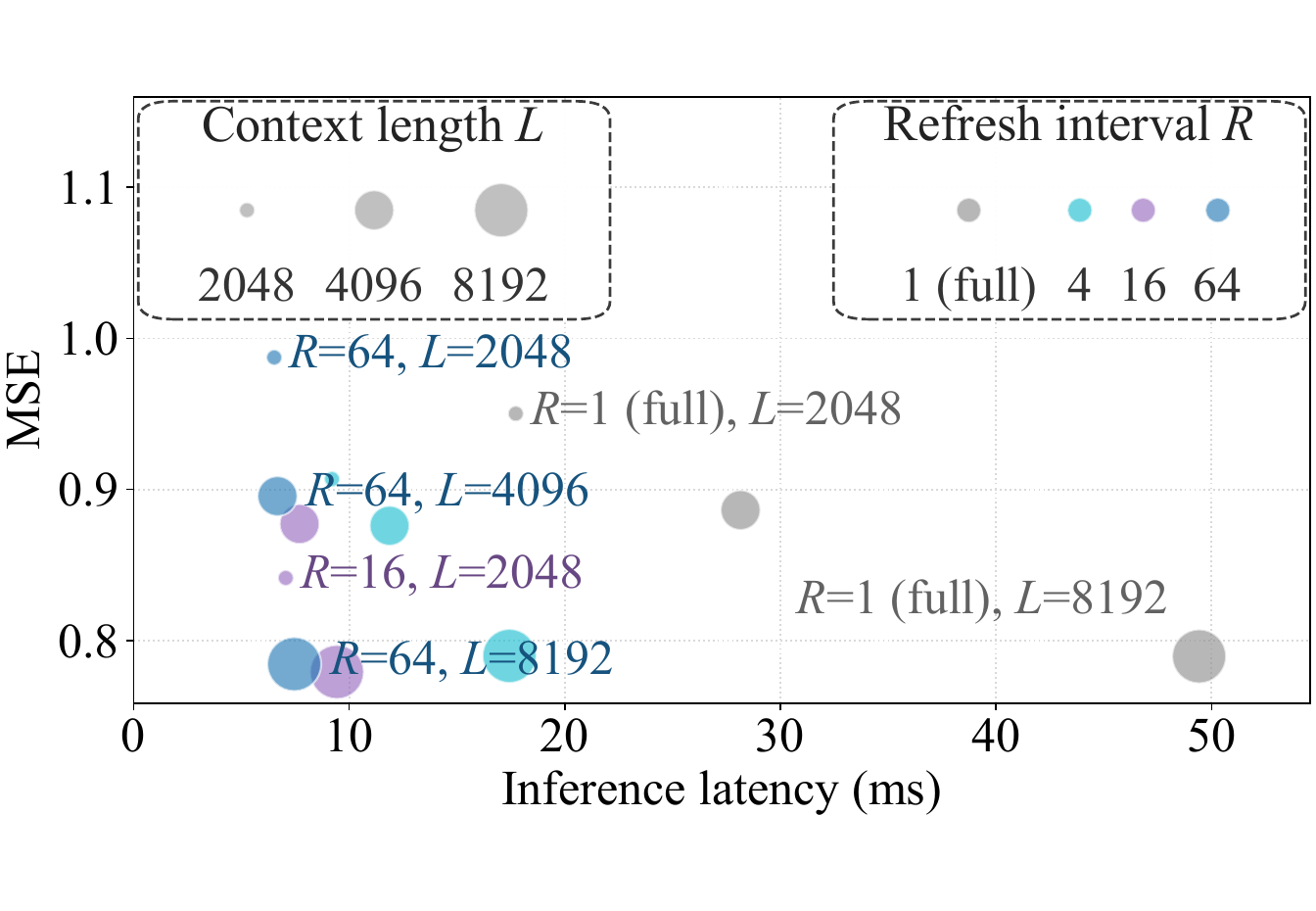}
\caption{Latency-accuracy trade-off by varying $L$ and $R$.}
\Description{A scatter plot places refresh-interval and context-length
configurations by update latency and forecast MSE.}
\label{fig:exp-weather-cost}
\end{figure}

\paragraph{Context length and refresh period.}
On Weather, full-recompute MSE falls from 1.362 at $L=512$ to 0.789 at
$L=8192$, then rises to 0.809 at $L=16384$
(Figure~\ref{fig:exp-weather-kl}). At $L\geq4096$, the three plotted
reuse periods stay within $2\%$ of full-recompute MSE. At $L=8192$,
$R=16$ and 64 give $5.2\times$ and $6.6\times$ speedups, close to the
$5.2\times$ and $6.7\times$ predicted from the measured fast-step cost in
Equation~\eqref{eq:avg-cost}. At $L=512$, the cache has much less work
to save and $R=64$ raises MSE by $16\%$.

\paragraph{Latency budget.}
At a 17.7\,ms budget, full inference fits 2048 observations. Rolling fits
8192 at $R=4$ and takes 17.4\,ms, reducing MSE by $17\%$.
At that longer history, $R=16$ reduces latency further to 9.4\,ms and
gives MSE 0.779 (Figure~\ref{fig:exp-weather-cost}). Of the nine rolling
settings shown, eight improve both time and error over at least one
full-recompute setting. When the service already uses $L=8192$, the
corresponding benefit is a faster update at a similar MSE.

\begin{figure}[t]
\centering
\includegraphics[width=.92\linewidth,trim=0 24 0 25,clip]{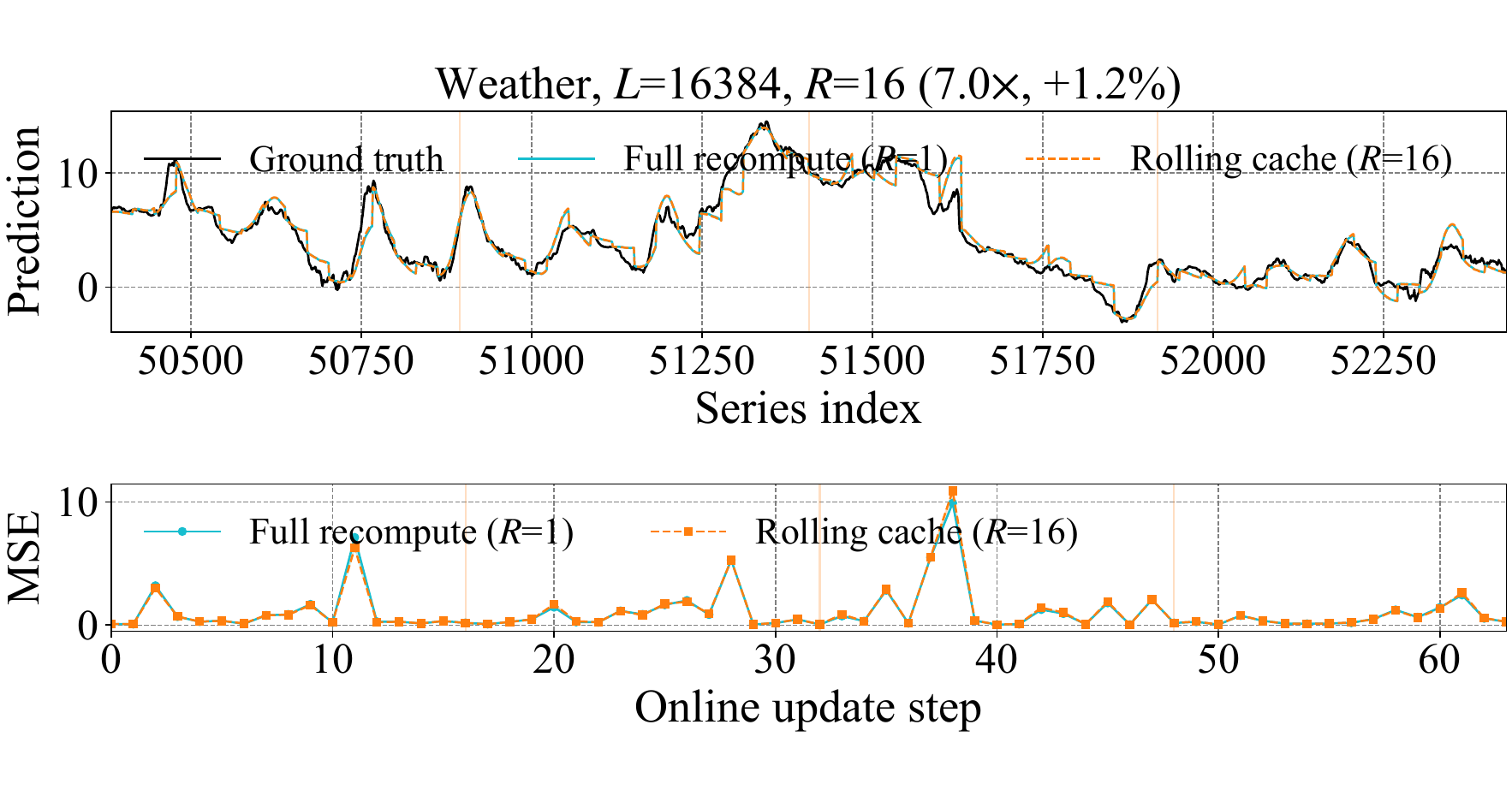}
\caption{Forecasts and per-update $\mathrm{MSE}$ along one stream.}
\Description{Two aligned time-series plots show a stitched forecast stream
over ground truth and the per-update MSE of the rolling and full-recompute
paths of TimesFM-3.0, with the start of each refresh cycle marked by a
vertical line.}
\label{fig:exp-online}
\end{figure}

\paragraph{Variation within a stream.}
Figure~\ref{fig:exp-online} follows the median of five Weather windows at
$L=16384$, $R=16$. Across 64 updates, MSE changes from 1.048 to
1.061 ($+1.2\%$) at $7.0\times$ speedup. The four hardest updates are
shared by both paths. Each refresh restores the full forecast, while the
difference can change sign between refreshes. Across the five windows,
the MSE change ranges from $+0.03\%$ to $+1.3\%$.

\subsection{Comparative Analysis}
\label{sec:exp-append}

\begin{figure}[t]
\centering
\includegraphics[width=\linewidth]{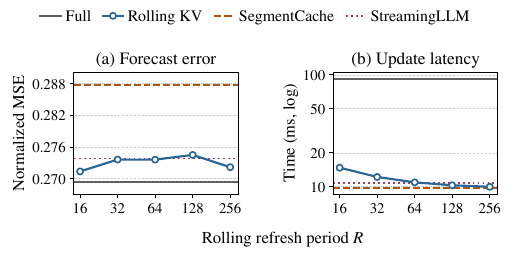}
\caption{ETTm2 normalized forecast error and mean time per seven-channel
update at $L=4096$. Rolling uses $R\in\{16,32,64,128,256\}$.
Horizontal lines give the three fixed baselines. Times include prefill,
refreshes and resets. Bars and bands show one standard deviation across
three replays of the same 256 held-out origins.}
\Description{The left panel compares normalized MSE and the right panel
compares update time for Rolling KV at five refresh periods against full
recomputation, SegmentCache, and StreamingLLM on ETTm2.}
\label{fig:exp-append-only}
\end{figure}

\paragraph{Four cache policies.}
Each TimesFM-3.0 update ingests 32 observations and forecasts the next
64 using the median quantile. All policies use causal prefix normalization
with whole-window detrending disabled. Full recomputes all $N=L/P$
patches. Rolling keeps the latest $N$ patches and refreshes every $R$
updates. Inspired by the dense-attention panel in StreamTimer's
Figure~2~\cite{meng2026streamtimer}, \emph{SegmentCache} grows from one
patch to $N$, then resets its states, positions, and running statistics.
Our \emph{StreamingLLM} adaptation~\cite{xiao2024streamingllm} shares
rolling's full-window prefill and retains the first four patches and the
most recent $N-4$. It assigns each key its current cache-relative
position by applying RoPE before affine key normalization.

\paragraph{Selecting the ETTm2 window.}
We screened 512, 1024, 2048, 4096, 8192, 12288, and 15360 input points
on 256 origins starting at 48,800. A period qualified when rolling beat
StreamingLLM on raw MSE or was faster with raw MSE within $0.5\%$. At $L=4096$, 8192, and 12288 all five periods qualified and two
improved both metrics. Median raw-MSE reductions of $2.32\%$, $1.05\%$,
and $0.84\%$, respectively, favored 4096.

\paragraph{Four policies on later targets.}
Figure~\ref{fig:exp-append-only} uses 256 new forecast origins starting
at 57,920 on one A100 PCIe in FP32. For nMSE, we divide each channel's
squared error by its variance over the preceding 8192 observations.
At $R=256$, rolling takes 9.94\,ms per update versus 10.74\,ms for
StreamingLLM and 91.97\,ms for Full. Raw MSE is 6.6350 versus 6.6237
for StreamingLLM ($+0.17\%$). Only $R=256$ meets the held-out
criterion. Its lower nMSE (0.27217 versus 0.27382) reflects a different
weighting of channels. Five of seven channels have lower raw MSE,
but the increase on oil temperature outweighs their gains. SegmentCache
restarts at updates 1 and 129. It has the shortest mean latency
(9.62\,ms) and highest nMSE (0.28778).

The baseline determines how much time reuse can save. At $R=256$ on
these targets, the same rolling updates give a $9.25\times$ speedup
over Full and a $1.08\times$ speedup over StreamingLLM. Over these 256 updates, both caches pay for one full prefill and then encode one patch per request. StreamingLLM repositions its cached keys on those updates. Rolling keeps survivor keys in place and incurs additional refreshes only at shorter periods. The latency curves
cross between $R=64$ and $128$ (10.89 and 10.25\,ms for rolling).
At $R=128$ the raw-MSE increase is still $1.58\%$, above the $0.5\%$
tolerance used for selection. A latency crossing alone would thus
select a different period from the joint criterion.

\paragraph{A fixed configuration across eleven datasets.}
We compare rolling and StreamingLLM in BF16 on all 2,204 channels, with
$L=4096$ and $R=64$ selected on two time blocks. On a separate, earlier
block of each dataset, we warm up for 64 updates and measure the next
64, including one refresh. Each pair runs on the same A100. To measure
the cost of updating an entire dataset once, we sum GPU times over
batches of up to 64 channels.

Rolling is faster on all eleven datasets, by $1.07$--$1.66\times$.
It also lowers raw MSE on five: ETTh1, ETTh2, ETTm2, PEMS03, and
PEMS08. For example, the seven ETTm2 channels take 8.82\,ms per
update with rolling and 9.46\,ms with StreamingLLM, with $0.203\%$
lower raw MSE. A sixth dataset, Traffic, meets our criterion for
comparable error (within $0.5\%$). Rolling serves all 862 sensors
$1.66\times$ faster with a $0.107\%$ increase in raw MSE. These
counts use the same configuration on every dataset.

\paragraph{When batching improves throughput.}
The advantage grows with batch size on two workloads where we can
hold both channels and forecast origins fixed. On the 21 Weather
streams ($L=8192$, $R=64$), changing $B$ from 7 to 21 raises the
speedup from $1.13\times$ to $1.48\times$. On the first 64
Electricity channels ($L=8192$, $R=128$), changing $B$ from 16 to
64 raises it from $1.51\times$ to $2.56\times$. A rolling fast step
reuses keys already in position, so its cost grows slowly over the
measured batch sizes. A refresh costs more as $B$ grows, but only
one update in $R$ pays for it. For example, on the first 64 Solar streams
($L=15360$, $R=128$), 127 fast steps at 12.76\,ms and one refresh
at 871.42\,ms give a mean of 19.46\,ms. StreamingLLM takes 61.94\,ms
per update. Across the two scored blocks, rolling therefore serves
this batch $3.18\times$ faster with $1.08\%$ lower raw MSE.

The batch timings give a way to estimate the shortest period that
saves time before sweeping $R$ for accuracy. Let $T_s$ denote
StreamingLLM's mean update time at the intended batch size. When
$C_{\rm reuse}<T_s<C_{\rm refresh}$, Equation~\eqref{eq:cycle-cost}
gives the break-even condition
\[
   R > \frac{C_{\rm refresh}-C_{\rm reuse}}{T_s-C_{\rm reuse}}.
\]
For Weather at $B=7$, a fast update costs 8.65\,ms, a refresh
70.04\,ms, and StreamingLLM 10.82\,ms. These costs predict a saving
from $R=29$ onward. At $B=21$ the refresh grows to 160.00\,ms,
but the fast update still takes only 8.70\,ms while StreamingLLM
takes 16.37\,ms. The predicted threshold falls to $R=20$.
The larger batch recovers the cost of a refresh in fewer arrivals
because it saves more on each intervening update.

\paragraph{Accuracy after selecting the context.}
We ask two questions about $L$. If both policies must serve the same
history, can the service find a common $L$ and a rolling period $R$
that improve accuracy? If each policy can choose its own history,
does the advantage persist? We use BF16 and choose parameters on
one block before scoring on disjoint forecast targets. Screening
uses all channels on the four ETT datasets and Weather and eight
evenly spaced channels on each larger dataset.

For the common-history comparison, we screen five lengths from 2048
to 15360 and feasible periods from 1 to 256, selecting the pair with
the lowest ratio of rolling to StreamingLLM raw MSE. On later targets
beyond all screening horizons, rolling lowers raw MSE on seven of
eleven datasets when evaluated on all channels. When histories can
differ, each policy instead minimizes its own raw MSE on the same
tuning targets. We use the schedule admitting the most candidate
lengths, break ties in favor of longer histories, and score 32 later
targets. Rolling retains lower raw MSE on four datasets: ETTm1,
ETTm2, PEMS03, and PEMS08. We retest the two shortlisted PEMS gains
on every sensor at those same targets. On PEMS08, rolling reduces
raw MSE by $3.88\%$ across all 170 sensors, with lower error on 141.
On the 162 PEMS08 sensors omitted from tuning, raw MSE falls by
$3.90\%$, with lower error on 133 sensors. Here rolling uses 8192
points at $R=48$, whereas StreamingLLM selects 4096 points. PEMS03
favors frequent refreshes. Rolling rebuilds every other update
at 15360 points, and StreamingLLM uses 12288. Across the 350
additional PEMS03 sensors, raw MSE falls by $0.81\%$. On both
networks the advantage extends beyond the channels used to choose
the configurations. Its size depends on the network, and the
independent choices of history and refresh period contribute
jointly to the comparison.
Section~\ref{sec:cache-robustness} examines segment resets, arithmetic
precision, and latency over a refresh cycle.

\subsection{Sensitivity Analysis}
\label{sec:exp-models}
\label{sec:exp-datasets}

We compare one operating point per checkpoint, then allow each series to
choose its history and refresh period on TimesFM-3.0. These comparisons
use different full-recompute references.

\begin{figure}[t]
\centering
\includegraphics[width=.82\linewidth,trim=0 35 0 35,clip]{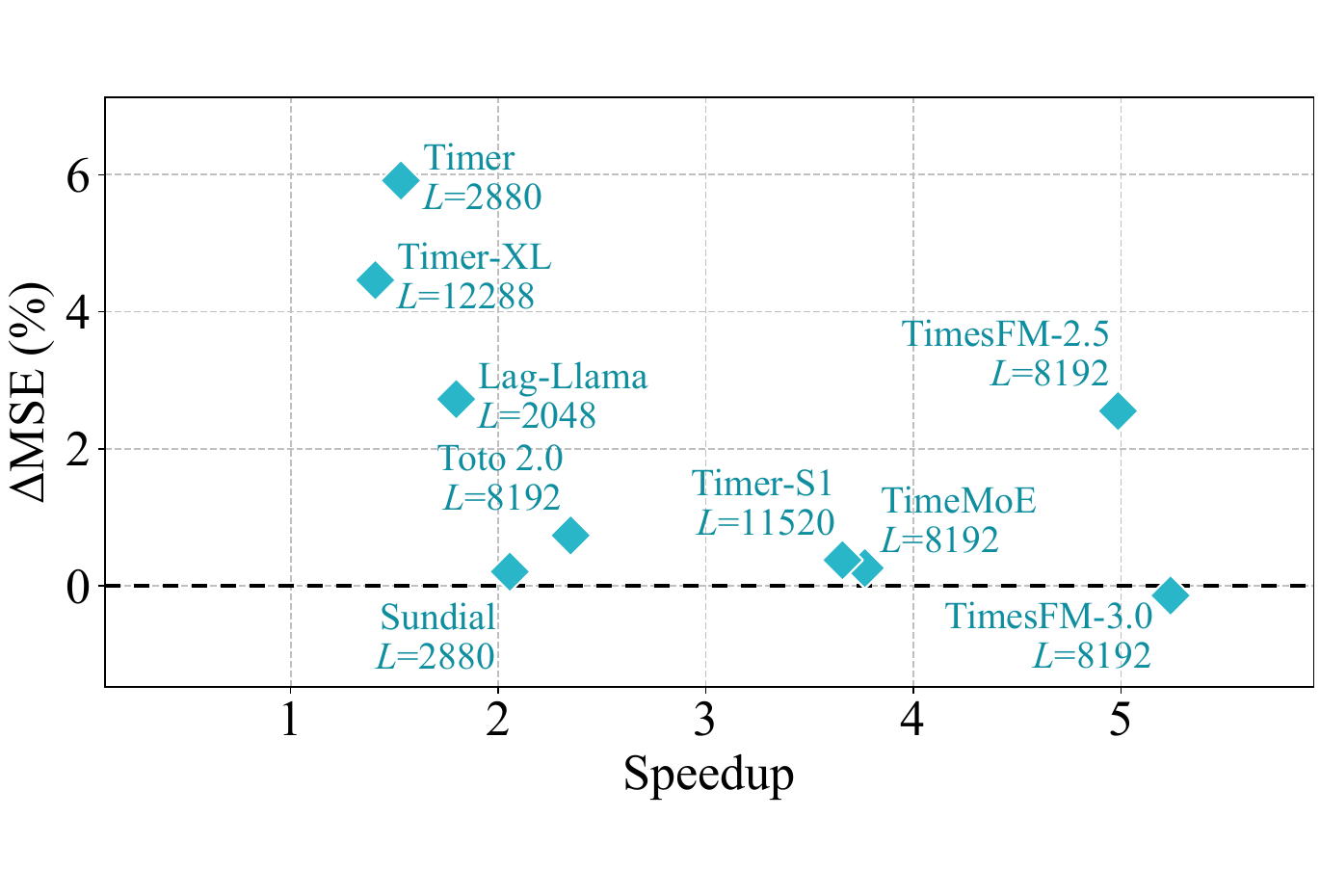}
\caption{Speedup and $\mathrm{MSE}$ change across checkpoints.}
\Description{A scatter plot places the nine checkpoints by speedup and
median MSE change. TimesFM-3.0 is the farthest-right point and lies just
below the zero-change line.}
\label{fig:exp-models}
\end{figure}

\begin{figure}[t]
\centering
\includegraphics[width=.82\linewidth,trim=0 32 0 30,clip]{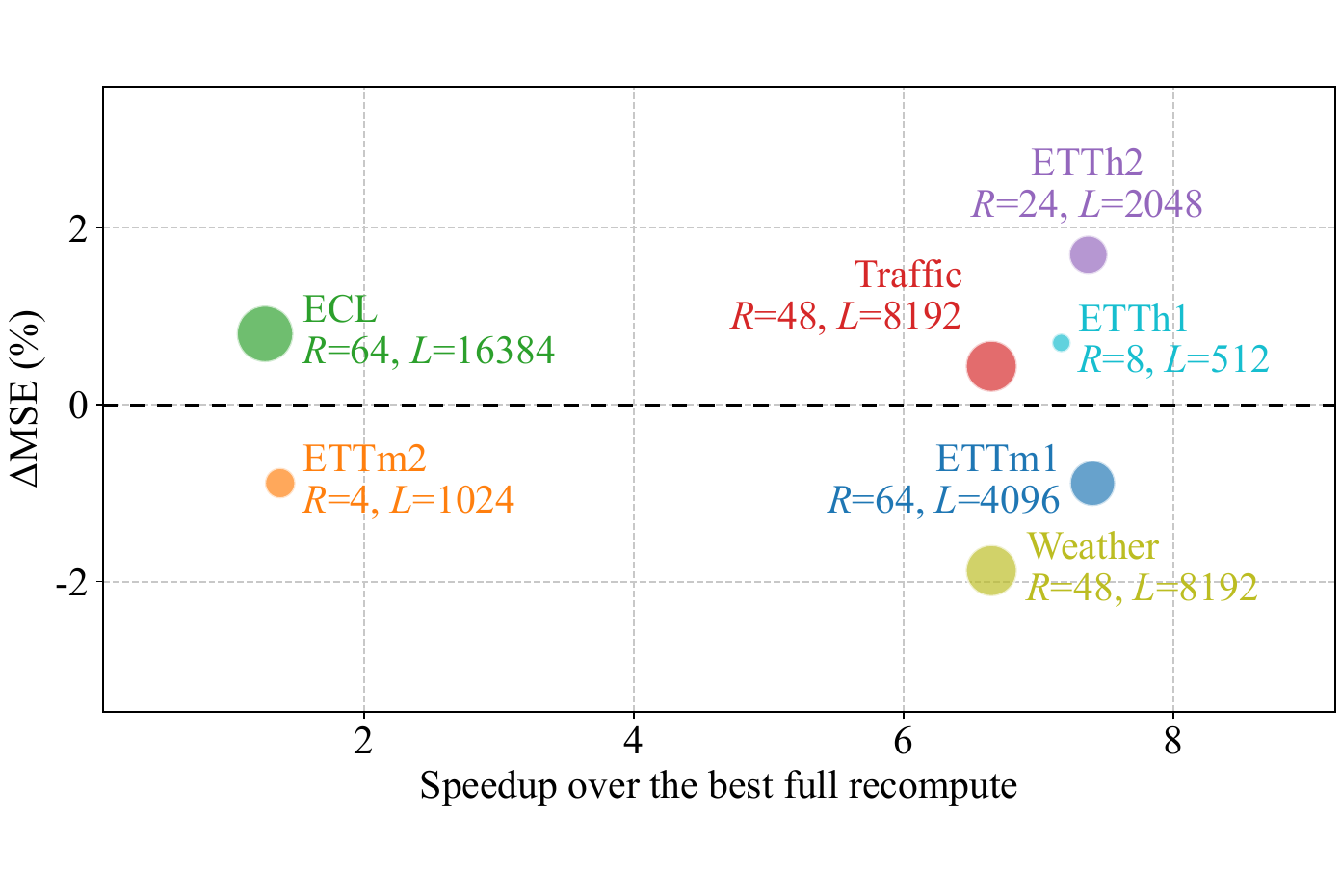}
\caption{Speedup and $\mathrm{MSE}$ change across datasets.}
\Description{A scatter plot places each dataset by the speedup and the MSE
change of its best configuration.}
\label{fig:exp-datasets-bubbles}
\end{figure}

\paragraph{Across checkpoints.}
At the operating points in Figure~\ref{fig:exp-models}, all nine
checkpoints reduce mean update latency. Speedups range from $1.41\times$
for Timer-XL to $5.24\times$ for TimesFM-3.0. Median MSE rises by $0.20\%$ for Sundial, $0.26\%$ for TimeMoE, $0.37\%$ for Timer-S1, and $0.73\%$ for Toto~2.0. TimesFM-3.0 lowers median MSE by $0.14\%$, bringing the number with an absolute change below $1\%$ to five of nine. Timer has the largest change ($+5.9\%$).
The cross-model sweep uses five seeded windows per dataset where available.
Timer and Sundial use the earlier single-window measurements for each dataset.
We fix both TimesFM checkpoints at $(L,R)=(8192,16)$ and TimeMoE at
$(8192,4)$. For the other checkpoints, the selection excludes contexts whose full MSE
exceeds $1.5$ times the best full-context MSE and candidate median MSE
reductions greater than $1\%$. At the eligible context with the largest
available speedup, it selects the fastest period under a $5\%$ median MSE
budget, or the period with the smallest error increase if none qualifies. The range reflects the
amount of work saved at each update. Timer has only 30 input tokens at
its maximum context, and Sundial still runs its sampling head on both paths.

\paragraph{Across datasets.}
For each series, Figure~\ref{fig:exp-datasets-bubbles} uses as its
reference the full-recompute context with the lowest MSE. We choose the
fastest $(L,R)$ within $2\%$ of that error. Speedups range from $1.3\times$
on Electricity to $7.4\times$ on ETTm1 and ETTh2. On ETTh1, a shorter
window contributes a $4.5\times$ speedup and reuse contributes another
factor of $1.6$. Traffic and Weather keep the reference context of
8192 points and gain $6.7\times$ from reuse alone. Applying that same
$(8192,48)$ setting to ETTm2 and Electricity would raise MSE by $11.5\%$
and $6.9\%$, respectively.

\subsection{Breakdown Analysis}
\label{sec:kv-diagnostic}
\label{sec:exp-time}

We follow the arriving patch through normalization, tokenization, the
20 decoder layers, and the forecast head. Layer $\ell$ maps $h_\ell$ to
$h_{\ell+1}$, with $h_{20}$ feeding the head. On Weather we run all 21
channels at 295 daily targets ($L=8192$, FP32, explicit attention). For
$R\in\{4,16,64\}$ we compare the cache at age $R-1$ with full inference.
Each plotted deviation is the median relative $\ell_2$ difference over
6,195 channel--target pairs. For timing, we take the median of 200
runs per operation. Their sum is within $2\%$ of the unsplit update.

\begin{figure}[t]
\centering
\includegraphics[width=.92\linewidth]{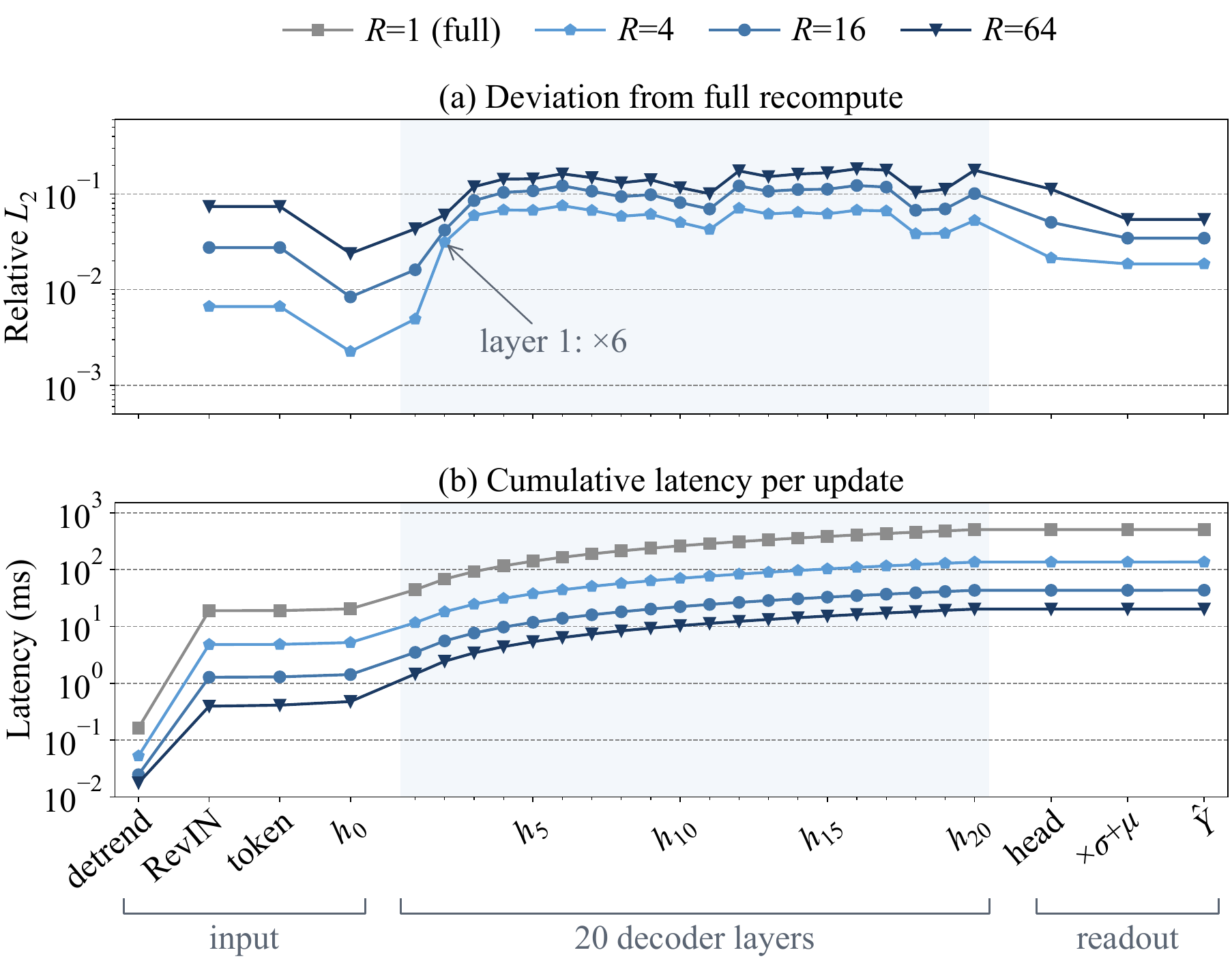}
\caption{Deviation and time cost along the forward pass.}
\Description{Two line charts over the stations of the forward pass: the
relative deviation between the rolling cache and full recomputation, and the
cumulative time of one update, one curve per refresh period.}
\label{fig:mech-profile}
\end{figure}

\begin{figure}[t]
\centering
\includegraphics[width=.92\linewidth]{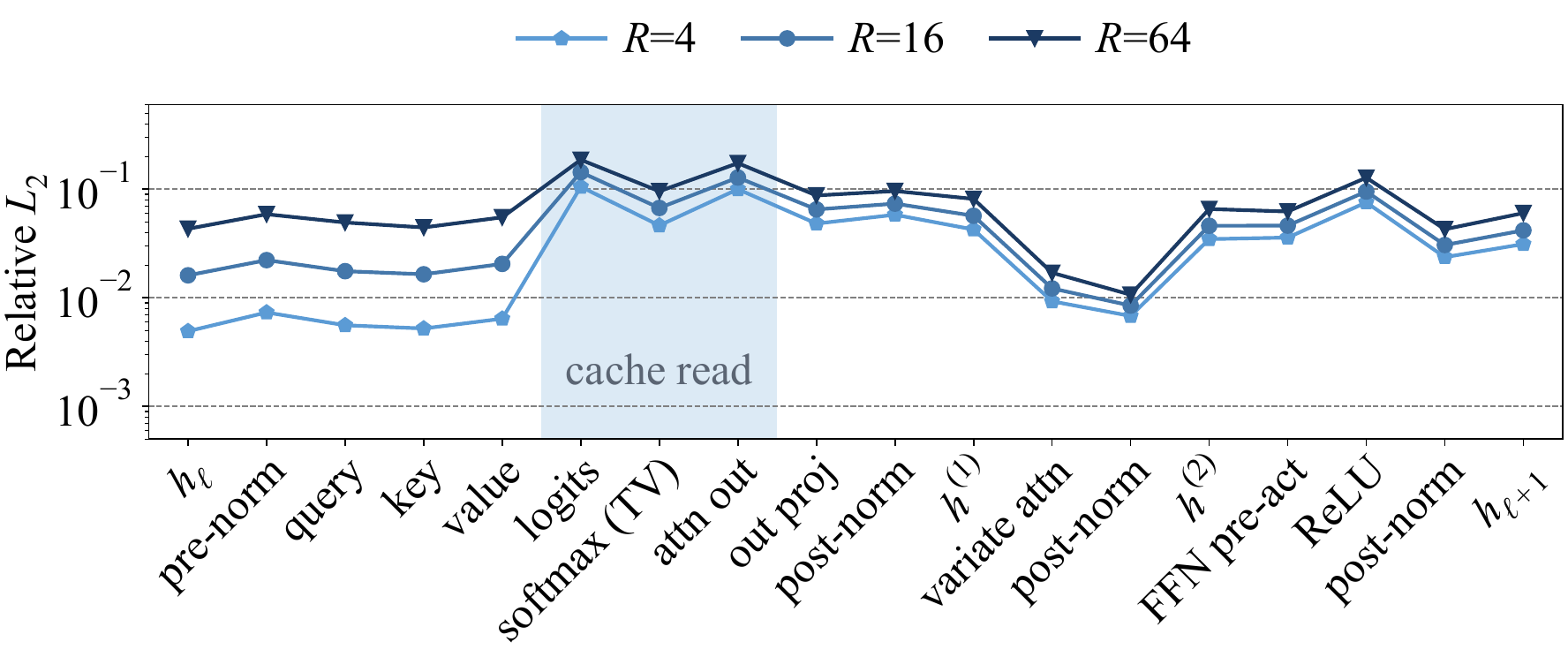}
\caption{Deviation at each step inside a decoder layer.}
\Description{A line chart of the relative deviation between the rolling cache
and full recomputation at each operation inside layer 1, one curve per
refresh period.}
\label{fig:mech-inside}
\end{figure}

\paragraph{Where time is saved.}
A full update of this 21-stream batch takes 506\,ms, including 484\,ms
in the decoder. A fast update takes 12.6\,ms. With the refresh included, mean speedups
over full inference reach $3.7\times$ at $R=4$, $11.7\times$ at $R=16$,
and $25.0\times$ at $R=64$
(Figure~\ref{fig:mech-profile}). These ratios include the work of encoding the
arriving patch through all 20 layers.

\paragraph{Where deviation arises.}
At $R=4$ the relative gap grows from 0.0049 at $h_1$ to 0.031 at $h_2$,
the first layer that reads potentially stale survivor states. At the
forecast it falls to 0.019. The corresponding forecast gaps at $R=16$
and 64 are 0.035 and 0.054. Within layer~1, the new patch's own value
deviates by 0.006, 0.021, and 0.055 at the three periods. After attending
to survivors, those gaps are 0.100, 0.128, and 0.174
(Figure~\ref{fig:mech-inside}). The small gap before the first cache read
comes from the running normalization statistics. This is consistent with
the aligned-input condition of Proposition~\ref{prop:depth}.

\begin{figure}[t]
\centering
\includegraphics[width=.92\linewidth]{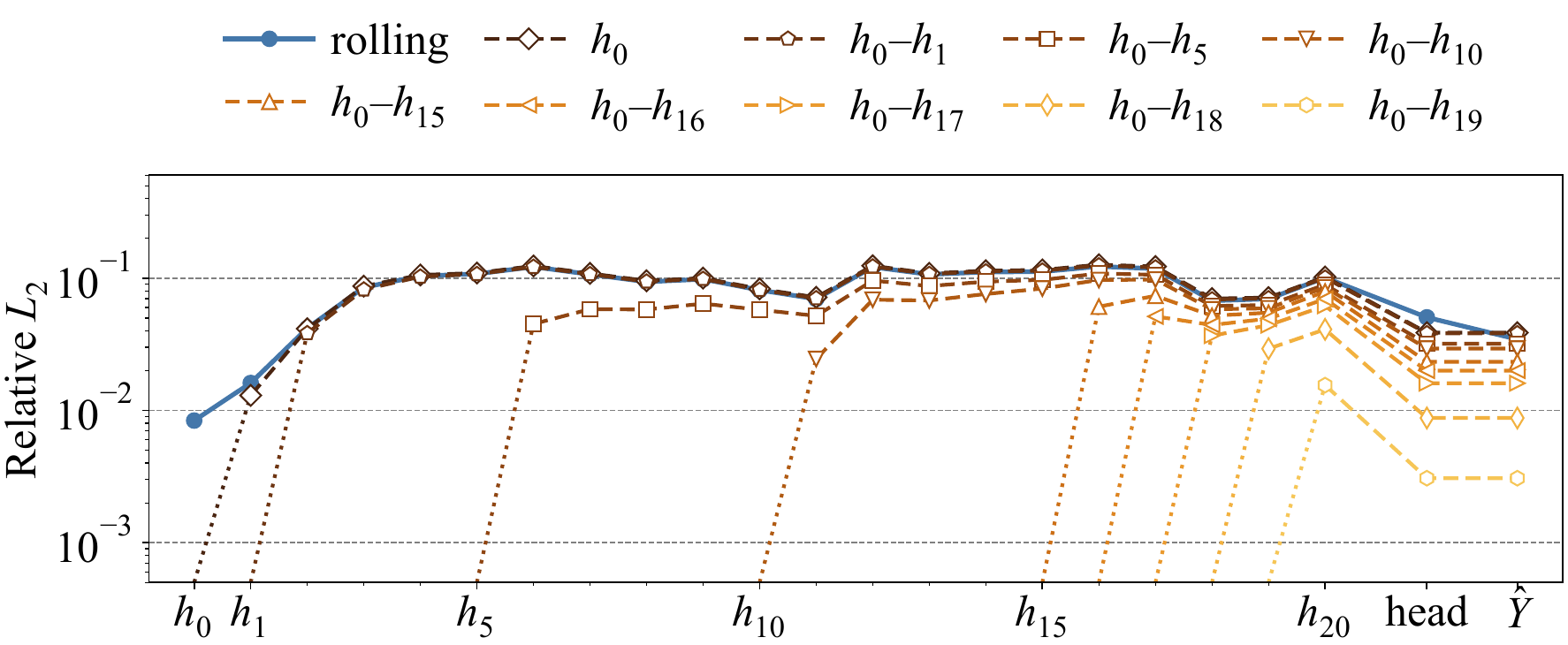}
\caption{Deviation with the new patch exact through $h_m$.}
\Description{A line chart compares the rolling cache with runs whose new-patch
state is exact up to a given layer; each such run restarts low after its cut
and returns toward the rolling curve.}
\label{fig:mech-exact}
\end{figure}

\paragraph{Restoring an intermediate state.}
At $R=16$ we replace the new patch's state $h_m$ with the full-inference
value and keep the later cached keys and values
(Figure~\ref{fig:mech-exact}). A correction through $h_1$ still gives a
relative gap of 0.038 at $h_2$, close to 0.042 without correction. A
correction through $h_{10}$ still leaves 0.085 at $h_{20}$.
Correcting through $h_{18}$ reduces the forecast gap from 0.035 to
0.0088, and replacing $h_{20}$ restores the full forecast bitwise.
The surviving keys and values can thus reintroduce error even when the
new patch enters a layer with its exact state.

\begin{figure*}[t]
\centering
\includegraphics[width=.49\linewidth]{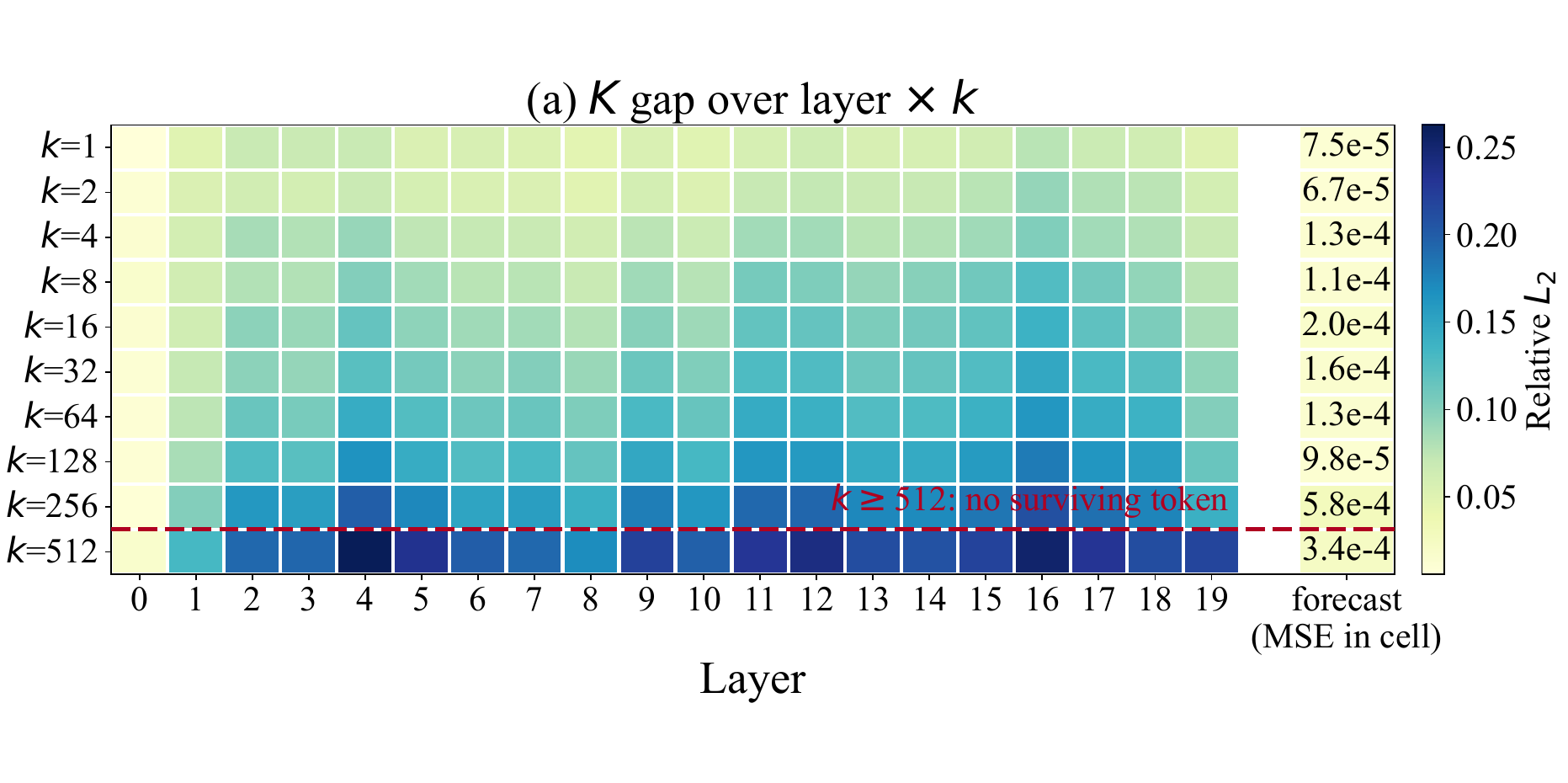}\hfill
\includegraphics[width=.49\linewidth]{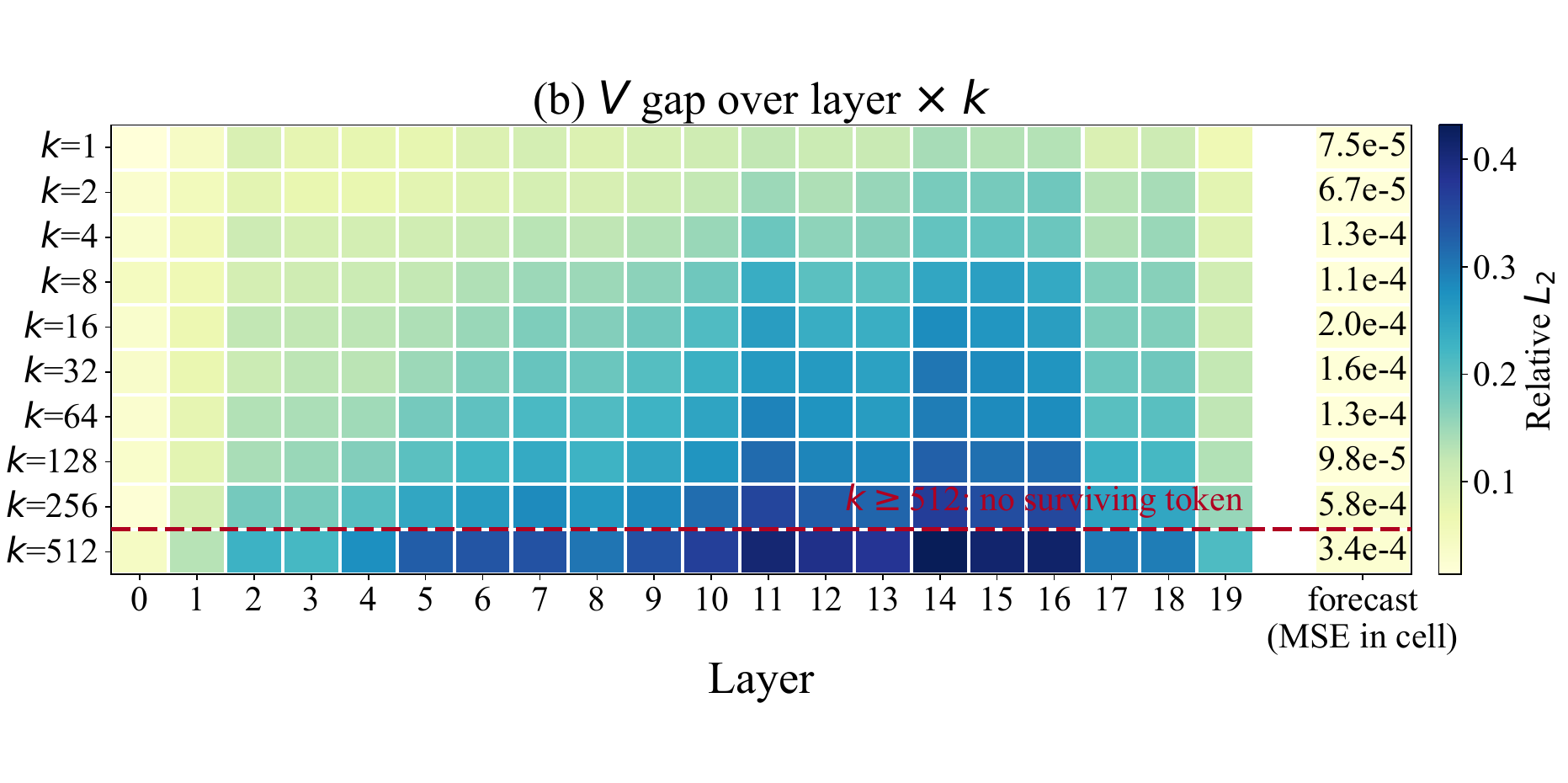}
\caption{Cache deviation over a complete 512-patch window turnover.
The heatmaps show the relative $\ell_2$ difference from full
recomputation for position-aligned keys (left) and values (right).
Rows give the number of fast updates since the refresh. Columns follow
the 20 layers. The separate forecast column compares the two outputs
on the same window.}
\Description{Heatmaps place cache age on the vertical axis and layer
depth on the horizontal axis. The largest value differences occur in
intermediate layers. The forecast differs less than those internal states.}
\label{fig:cache-turnover}
\end{figure*}

\paragraph{Following the cache through one turnover.}
The layer diagnostic above follows the arriving patch. To examine the
surviving patches together, we track a single synthetic series with
several periods through 512 consecutive evictions. TimesFM-3.0 starts
from an exact 16,384-point prefill ($N=512$, $P=32$). After each
eviction we compare with a fresh pass on exactly the same observations,
using FP32 and a 128-point forecast. The ring is read in chronological
order. We rotate the rolling keys into the reference positions before
measuring their difference, accounting for the checkpoint's learned key
normalization. Values carry no rotary position encoding and can be
compared directly.

Figure~\ref{fig:cache-turnover} shows the mean over layers rising from
0.056 to 0.201 for keys and from 0.094 to 0.308 for values between
ages 1 and 512. At age 512 all patches from the last prefill have been
evicted, yet the value difference reaches 0.432 at layer 14. Each patch
now in the ring entered through a fast update and could read states
that already differed from full inference. Turning over all physical
slots therefore does not restore exact inference. A refresh recomputes
the surviving rows together and removes those inherited differences.
The relative forecast deviation is 0.024 at age 512, compared with
0.028 at age 256. Its magnitude on this stream does not track the
layer-averaged value difference monotonically.

\paragraph{Forecast deviation and observed error.}
We also score the rolling forecasts against the next 64 observations.
This diagnostic fixes cache age $k$ at 1, 4, 16, or 64 fast updates since
a refresh. For each age we score the same daily targets at $L=8192$.
We divide squared errors by the preceding context variance before pooling
channels and compare with full recomputation at each target. On Weather,
the relative changes in this normalized MSE range from $-0.29\%$ to
$+0.04\%$. The four pointwise 95\% moving-block bootstrap intervals all
include zero. On ETTm2, all seven channels at 619 daily targets give
4,333 channel--target pairs per age. The estimated changes are
$-0.30\%$, $-0.40\%$, $-0.58\%$, and $-0.84\%$, respectively.
At age 64, the interval is $[-2.40\%,-0.56\%]$. We resample target
dates in blocks of 57 days for Weather and 86 for ETTm2 to account
for overlapping observation windows.

The sign has a simple interpretation. Let $e=Y^F-Y$ be the full
forecast residual and $d=\widetilde Y-Y^F$ the change introduced by
reuse. The change in squared error is
$2\langle e,d\rangle+\|d\|_2^2$. Two forecasts can diverge while the
rolling forecast moves closer to the observations if the cross term
is sufficiently negative. This distinction matters on ETTm2, where at
age 64 the median relative forecast deviation is 0.049 and the observed
normalized MSE falls. A bound on $\|d\|$ controls the size of the
perturbation. Forecast targets determine the sign of the error change.

\begin{figure}[t]
\centering
\includegraphics[width=\columnwidth]{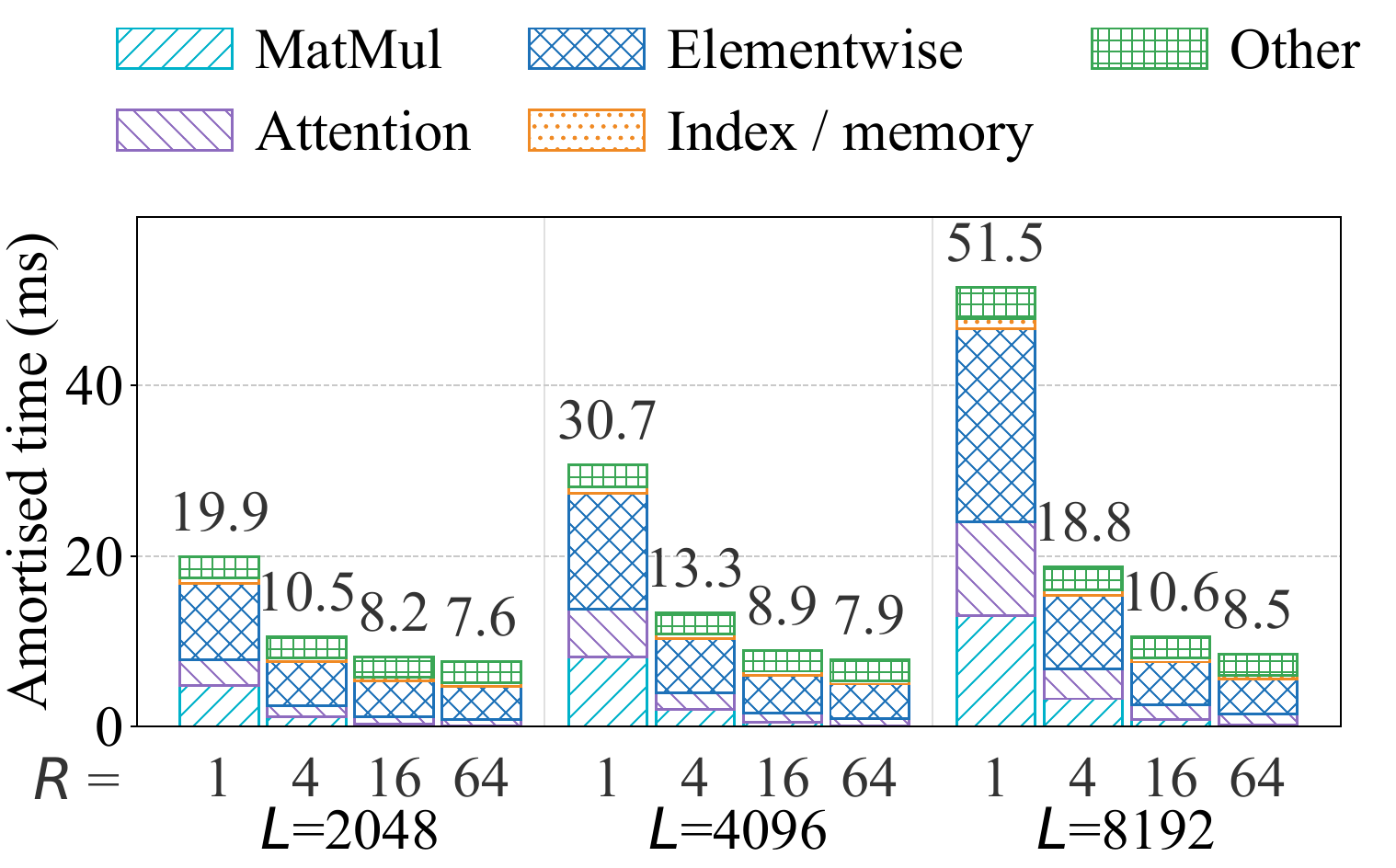}
\caption{GPU kernel time per update for TimesFM-3.0 at batch size one.
Each bar averages one full refresh and $R-1$ fast updates. The bands
show how much each class of kernel contributes.}
\Description{Stacked bars at three context lengths show that the full
pass grows with history length while the cost of fast updates changes
little.}
\label{fig:kernel-cost}
\end{figure}

\paragraph{Why longer contexts save more time.}
For a single stream, increasing $L$ from 2048 to 8192 points raises
full-step GPU kernel time from 19.93 to 51.54\,ms. Over the same range,
fast-step kernel time rises only from 7.42 to 7.83\,ms
(Figure~\ref{fig:kernel-cost}). At $L=8192$, elementwise operations
account for 22.74\,ms of the full pass, matrix multiplication for
13.00\,ms, and attention for 10.97\,ms. Encoding only the arriving row
saves work in all three classes. Each bar sums GPU kernel durations,
so concurrent kernels contribute separately. For the same 8192-point
full pass, the observed wall time is 49.12\,ms.

\subsection{Cache-Policy Robustness}
\label{sec:cache-robustness}

We examine forecast error after segment resets, the effect of arithmetic
precision on forecast accuracy, and latency within a refresh cycle.

\begin{figure}[t]
\centering
\includegraphics[width=\linewidth]{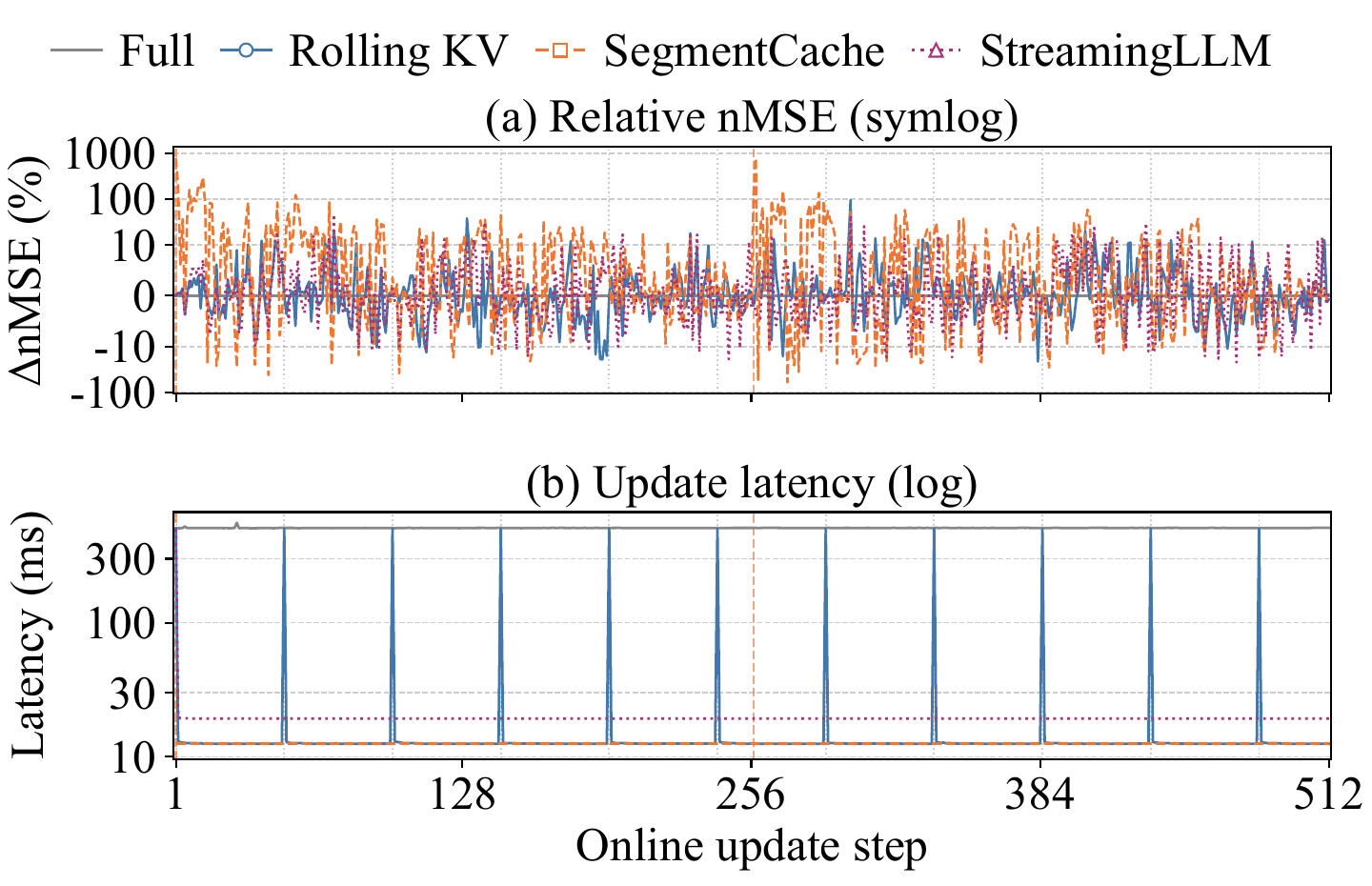}
\caption{Forecast error after a segment reset on Weather. All 21 streams
share a batch at $L=8192$. The top panel shows per-update nMSE change
relative to Full. The bottom panel shows latency. Vertical lines mark rolling
refreshes ($R=48$, dotted) and SegmentCache resets (dashed).}
\Description{Over 512 consecutive updates SegmentCache error spikes at
the start of each segment. The upper axis is symmetric logarithmic with
a linear range of plus or minus ten percent. The lower axis is logarithmic.}
\label{fig:exp-append-only-stream}
\end{figure}

\paragraph{Continuous service.}
From observed index 31872, we score 512 consecutive FP32 Weather updates,
including two resets. Latencies average per-update medians from three replays.
Rolling gives nMSE 0.31975 at 23.14\,ms per batch update, compared with
0.31876 at 509.61\,ms for Full. SegmentCache averages 0.34674 at
12.53\,ms and StreamingLLM 0.31926 at 20.20\,ms.
Figure~\ref{fig:exp-append-only-stream} locates SegmentCache's error
in its short-history phase. Its first eight forecasts after each reset
have $94.91\%$ higher aggregate nMSE than Full, whereas its final
32 have $0.275\%$ lower nMSE.

\paragraph{Matched precision.}
We compare rolling and StreamingLLM at $L=8192$, $R=64$ on all channels.
Origins are evenly spaced on the 32-point grid in the last $30\%$ of each
series. Each episode has 64 warm-up and 64 scored updates. FP32 uses the
first, third, and fifth of five BF16 origins. Both BF16 paths retain FP32
running statistics and disable TF32. Raw MSE includes every channel,
including the constant Electricity channel. The normalized metric omits
terms with zero preceding-window variance. Each PEMS sensor contributes
its first recorded feature and Solar uses all 137 columns. The input
convention interpolates values at or below $-9000$ and retains observed
zeros. Only Weather has such flagged values in these eleven datasets,
and all precede the first scored origin in this precision check.

In FP32, the ratio of rolling raw MSE to StreamingLLM raw MSE
has a geometric mean of 1.00017 across the eleven datasets
on matched forecast origins. On ETTm2, rolling raw MSE is $0.521\%$ higher
in FP32 and $0.684\%$ higher in BF16 on the same three starts. Ten datasets
retain their ranking under BF16. On Electricity the raw-MSE change moves
from $+0.164\%$ to $-0.313\%$. Forecast MSE and nMSE can also rank two
policies differently because only nMSE reweights the channels by their
recent variances.

An independent chronological-cache implementation using
the published StreamingLLM eviction routine agrees with the FP32 adapter
within $1.60\times10^{-7}$ relative forecast error on the tested cases.
At capacities of 16 and 256 patches the tested BF16 eager and
graph-replay forecasts also agree bitwise.

\paragraph{Latency within a refresh cycle.}
On the 64-stream Solar workload, one update in 128 rebuilds the cache.
The 99th percentile of rolling latency is 13.25\,ms, below the
19.46\,ms cycle mean, because the 871.42\,ms refresh falls above that
percentile. On Weather ($B=21$, $R=64$), refreshes account for more
than one percent of updates. The 99th percentile reaches 159.99\,ms,
close to the 160.00\,ms mean refresh time. A deadline on every forecast
must therefore accommodate the refresh itself.
On Solar, refreshes account for $0.78\%$ of requests but $35.0\%$ of
total update time. On Weather the shares are $1.56\%$ and $22.6\%$.
Each Solar batch advances 64 series by one patch and forecasts the next
64 observations for each. Timing fast updates alone would predict about
5,020 series forecasts per second. The complete cycle delivers about 3,290.

\section{Related Work}
\label{sec:related-work}

\paragraph{Incremental queries and inference.}
Incremental view maintenance propagates changes through a query
plan~\cite{gupta1993maintaining,budiu2023dbsp}. Window aggregators
reuse panes or partial aggregates as records arrive and
expire~\cite{li2005panes,tangwongsan2015sliding}. In a dense attention
stack, expiration changes the hidden states of surviving rows, which
are themselves inputs to the next layer (Lemma~\ref{lem:eviction}).
Bounded-staleness and approximate-query systems specify tolerable
inconsistency or answer error~\cite{yu2002conit,bailis2012pbs,agarwal2013blinkdb}.
Here reuse perturbs the forecast, with the deviation bounded over one
refresh cycle under the assumptions of Section~\ref{sec:analysis}.
NoScope and related systems filter expensive model calls~\cite{kang2017noscope,lu2018predicates}.
Rolling saves work inside each call and forecasts at every arrival.

\paragraph{KV reuse in language models.}
PagedAttention manages KV memory during generation~\cite{kwon2023pagedattention}.
Prompt caches and radix trees reuse exact shared prefixes~\cite{gim2024promptcache,zheng2024sglang},
and CacheBlend selectively recomputes states when text chunks are
assembled~\cite{yao2025cacheblend}. H$_2$O and StreamingLLM select which
tokens occupy a fixed cache~\cite{zhang2023h2o,xiao2024streamingllm}.
StreamingLLM retains initial attention sinks alongside recent tokens.
Our fixed-window policy expires the oldest observation and periodically
recomputes all surviving states. Section~\ref{sec:exp-append} compares
the two retention policies at equal capacity. Sliding-window attention in
Mistral and segment recurrence in Transformer-XL define the context seen
by the model itself~\cite{jiang2023mistral,dai2019transformerxl}. Here
the reference decoder attends densely to its specified window.

\paragraph{Streaming time-series models.}
StreamTimer stabilizes autoregressive forecasts with cache-consistent
normalization, a retained register token, and attention-based token selection~\cite{meng2026streamtimer}.
Pichler et al.\ characterize exact incremental forecasts for causal
models on edge devices, including a growing KV cache for causal
attention~\cite{pichler2026edge}. Our reference is full inference on
the most recent $N$ \emph{observed} patches of a pretrained dense decoder.
A refresh restores the shared patches to their exact states after eviction.
SegmentCache measures dense attention with periodic resets.

\section{Conclusion}

Rolling KV encodes one arriving patch between full refreshes. The period
limits cache age and, under the stated assumptions, forecast deviation.
Longer histories pay off when they improve forecasts and dominate encoding
time. On Weather, four times more history at the same latency budget
reduces MSE by $17\%$. On held-out ETTm2 targets, $R=256$ gives a $1.08\times$ speedup
over StreamingLLM with a $0.17\%$ increase in raw MSE. On 64 Solar
streams, rolling is $3.18\times$ faster
than StreamingLLM with $1.08\%$ lower raw MSE across two blocks.
Jointly selecting context and refresh period requires timing complete
cycles and scoring held-out targets.

\par\vfill
\begin{acks}
This work is supported in part by 
the National Science and Technology Major Project (2026ZD1611203, 2025ZD1601701),
the National Key Research and Development Plan (2024YFB3311901), 
the National Natural Science Foundation of China (62232005), 
Beijing National Research Center for Information Science and Technology (BNR2025RC01011), and
Beijing Key Laboratory of Industrial Big Data System and Application. 
OpenAI Codex assisted with experimental analysis and manuscript editing.
\end{acks}

\clearpage
\bibliographystyle{ACM-Reference-Format}
\bibliography{sample}

@inproceedings{vaswani2017attention,
  author    = {Ashish Vaswani and Noam Shazeer and Niki Parmar and Jakob Uszkoreit and
               Llion Jones and Aidan N. Gomez and {\L}ukasz Kaiser and Illia Polosukhin},
  title     = {Attention Is All You Need},
  booktitle = {Advances in Neural Information Processing Systems},
  volume    = {30},
  pages     = {5998--6008},
  year      = {2017},
  url       = {https://proceedings.neurips.cc/paper/2017/hash/3f5ee243547dee91fbd053c1c4a845aa-Abstract.html}
}

@inproceedings{nie2023patchtst,
  author    = {Yuqi Nie and Nam H. Nguyen and Phanwadee Sinthong and Jayant Kalagnanam},
  title     = {A Time Series Is Worth 64 Words: Long-Term Forecasting with Transformers},
  booktitle = {The Eleventh International Conference on Learning Representations},
  year      = {2023},
  publisher = {OpenReview.net},
  address   = {Kigali, Rwanda},
  url       = {https://openreview.net/forum?id=Jbdc0vTOcol}
}

@inproceedings{das2024timesfm,
  author    = {Abhimanyu Das and Weihao Kong and Rajat Sen and Yichen Zhou},
  title     = {A Decoder-Only Foundation Model for Time-Series Forecasting},
  booktitle = {Proceedings of the 41st International Conference on Machine Learning},
  series    = {Proceedings of Machine Learning Research},
  volume    = {235},
  pages     = {10148--10167},
  year      = {2024},
  publisher = {PMLR},
  address   = {Vienna, Austria},
  url       = {https://proceedings.mlr.press/v235/das24c.html}
}

@inproceedings{liu2024timer,
  author    = {Yong Liu and Haoran Zhang and Chenyu Li and Xiangdong Huang and
               Jianmin Wang and Mingsheng Long},
  title     = {Timer: Generative Pre-Trained Transformers Are Large Time Series Models},
  booktitle = {Proceedings of the 41st International Conference on Machine Learning},
  series    = {Proceedings of Machine Learning Research},
  volume    = {235},
  pages     = {32369--32399},
  year      = {2024},
  publisher = {PMLR},
  address   = {Vienna, Austria},
  url       = {https://proceedings.mlr.press/v235/liu24cb.html}
}

@inproceedings{kwon2023pagedattention,
  author    = {Woosuk Kwon and Zhuohan Li and Siyuan Zhuang and Ying Sheng and
               Lianmin Zheng and Cody Hao Yu and Joseph E. Gonzalez and Hao Zhang and Ion Stoica},
  title     = {Efficient Memory Management for Large Language Model Serving with PagedAttention},
  booktitle = {Proceedings of the 29th Symposium on Operating Systems Principles},
  pages     = {611--626},
  year      = {2023},
  publisher = {ACM},
  address   = {Koblenz, Germany},
  doi       = {10.1145/3600006.3613165},
  url       = {https://arxiv.org/abs/2309.06180}
}

@inproceedings{shi2025timemoe,
  author    = {Xiaoming Shi and Shiyu Wang and Yuqi Nie and Dianqi Li and Zhou Ye and
               Qingsong Wen and Ming Jin},
  title     = {Time-{MoE}: Billion-Scale Time Series Foundation Models with Mixture of Experts},
  booktitle = {The Thirteenth International Conference on Learning Representations},
  year      = {2025},
  url       = {https://proceedings.iclr.cc/paper_files/paper/2025/hash/558d48c1f08675daa636e09bfe94a89e-Abstract-Conference.html}
}

@inproceedings{liu2025sundial,
  author    = {Yong Liu and Guo Qin and Zhiyuan Shi and Zhi Chen and
               Caiyin Yang and Xiangdong Huang and Jianmin Wang and Mingsheng Long},
  title     = {Sundial: A Family of Highly Capable Time Series Foundation Models},
  booktitle = {Proceedings of the 42nd International Conference on Machine Learning},
  year      = {2025},
  volume    = {267},
  series    = {Proceedings of Machine Learning Research},
  pages     = {39295--39317},
  publisher = {PMLR},
  url       = {https://proceedings.mlr.press/v267/liu25be.html}
}

@article{khwaja2026toto2,
  author  = {Emaad Khwaja and Chris Lettieri and Gerald Woo and Eden Belouadah and
               Marc Cenac and Guillaume Jarry and Enguerrand Paquin and Xunyi Zhao and
               Viktoriya Zhukov and Othmane Abou-Amal and Chenghao Liu and Ameet Talwalkar and
               David Asker},
  title   = {Toto 2.0: Time Series Forecasting Enters the Scaling Era},
  journal = {arXiv preprint arXiv:2605.20119},
  year    = {2026},
  url     = {https://arxiv.org/abs/2605.20119}
}

@article{liu2026timers1,
  author  = {Yong Liu and Xingjian Su and Shiyu Wang and Haoran Zhang and Haixuan Liu and
             Yuxuan Wang and Zhou Ye and Yang Xiang and Jianmin Wang and Mingsheng Long},
  title   = {Timer-{S1}: A Billion-Scale Time Series Foundation Model with Serial Scaling},
  journal = {arXiv preprint arXiv:2603.04791},
  year    = {2026},
  url     = {https://arxiv.org/abs/2603.04791}
}

@inproceedings{liu2025timerxl,
  author    = {Yong Liu and Guo Qin and Xiangdong Huang and Jianmin Wang and Mingsheng Long},
  title     = {Timer-{XL}: Long-Context Transformers for Unified Time Series Forecasting},
  booktitle = {The Thirteenth International Conference on Learning Representations},
  year      = {2025},
  url       = {https://proceedings.iclr.cc/paper_files/paper/2025/hash/d09820e292f915d77fa717d228c425ee-Abstract-Conference.html}
}

@article{rasul2023lagllama,
  author  = {Kashif Rasul and Arjun Ashok and Andrew Robert Williams and Hena Ghonia and
               Rishika Bhagwatkar and Arian Khorasani and Mohammad Javad Darvishi Bayazi and George Adamopoulos and
               Roland Riachi and Nadhir Hassen and Marin Bilo\v{s} and Sahil Garg and
               Anderson Schneider and Nicolas Chapados and Alexandre Drouin and Valentina Zantedeschi and
               Yuriy Nevmyvaka and Irina Rish},
  title   = {Lag-Llama: Towards Foundation Models for Probabilistic Time Series Forecasting},
  journal = {arXiv preprint arXiv:2310.08278},
  year    = {2023},
  url     = {https://arxiv.org/abs/2310.08278}
}

@inproceedings{zhou2021informer,
  author    = {Haoyi Zhou and Shanghang Zhang and Jieqi Peng and Shuai Zhang and Jianxin Li and
               Hui Xiong and Wancai Zhang},
  title     = {Informer: Beyond Efficient Transformer for Long Sequence Time-Series Forecasting},
  booktitle = {Proceedings of the AAAI Conference on Artificial Intelligence},
  volume    = {35},
  pages     = {11106--11115},
  year      = {2021},
  doi       = {10.1609/aaai.v35i12.17325}
}

@inproceedings{xiao2024streamingllm,
  author    = {Guangxuan Xiao and Yuandong Tian and Beidi Chen and Song Han and Mike Lewis},
  title     = {Efficient Streaming Language Models with Attention Sinks},
  booktitle = {The Twelfth International Conference on Learning Representations},
  year      = {2024},
  url       = {https://arxiv.org/abs/2309.17453}
}

@article{budiu2023dbsp,
  author  = {Mihai Budiu and Tej Chajed and Frank McSherry and Leonid Ryzhyk and Val Tannen},
  title   = {{DBSP}: Automatic Incremental View Maintenance for Rich Query Languages},
  journal = {Proceedings of the VLDB Endowment},
  volume  = {16},
  number  = {7},
  pages   = {1601--1614},
  year    = {2023},
  doi     = {10.14778/3587136.3587137}
}

@inproceedings{gupta1993maintaining,
  author    = {Ashish Gupta and Inderpal Singh Mumick and V. S. Subrahmanian},
  title     = {Maintaining Views Incrementally},
  booktitle = {Proceedings of the 1993 ACM SIGMOD International Conference on Management of Data},
  pages     = {157--166},
  year      = {1993},
  publisher = {ACM},
  address   = {Washington, DC, USA},
  doi       = {10.1145/170035.170066}
}

@article{li2005panes,
  author  = {Jin Li and David Maier and Kristin Tufte and Vassilis Papadimos and
             Peter A. Tucker},
  title   = {No Pane, No Gain: Efficient Evaluation of Sliding-Window Aggregates over Data Streams},
  journal = {ACM SIGMOD Record},
  volume  = {34},
  number  = {1},
  pages   = {39--44},
  year    = {2005},
  doi     = {10.1145/1058150.1058158}
}

@article{tangwongsan2015sliding,
  author  = {Kanat Tangwongsan and Martin Hirzel and Scott Schneider and Kun-Lung Wu},
  title   = {General Incremental Sliding-Window Aggregation},
  journal = {Proceedings of the VLDB Endowment},
  volume  = {8},
  number  = {7},
  pages   = {702--713},
  year    = {2015},
  doi     = {10.14778/2752939.2752940}
}

@article{yu2002conit,
  author  = {Haifeng Yu and Amin Vahdat},
  title   = {Design and Evaluation of a Conit-Based Continuous Consistency Model for Replicated Services},
  journal = {ACM Transactions on Computer Systems},
  volume  = {20},
  number  = {3},
  pages   = {239--282},
  year    = {2002},
  doi     = {10.1145/566340.566342}
}

@article{bailis2012pbs,
  author  = {Peter Bailis and Shivaram Venkataraman and Michael J. Franklin and
             Joseph M. Hellerstein and Ion Stoica},
  title   = {Probabilistically Bounded Staleness for Practical Partial Quorums},
  journal = {Proceedings of the VLDB Endowment},
  volume  = {5},
  number  = {8},
  pages   = {776--787},
  year    = {2012},
  doi     = {10.14778/2212351.2212359}
}

@inproceedings{agarwal2013blinkdb,
  author    = {Sameer Agarwal and Barzan Mozafari and Aurojit Panda and Henry Milner and
               Samuel Madden and Ion Stoica},
  title     = {{BlinkDB}: Queries with Bounded Errors and Bounded Response Times on Very Large Data},
  booktitle = {Proceedings of the 8th ACM European Conference on Computer Systems},
  pages     = {29--42},
  year      = {2013},
  publisher = {ACM},
  address   = {Prague, Czech Republic},
  doi       = {10.1145/2465351.2465355}
}

@article{kang2017noscope,
  author  = {Daniel Kang and John Emmons and Firas Abuzaid and Peter Bailis and
             Matei Zaharia},
  title   = {{NoScope}: Optimizing Neural Network Queries over Video at Scale},
  journal = {Proceedings of the VLDB Endowment},
  volume  = {10},
  number  = {11},
  pages   = {1586--1597},
  year    = {2017},
  doi     = {10.14778/3137628.3137664}
}

@inproceedings{lu2018predicates,
  author    = {Yao Lu and Aakanksha Chowdhery and Srikanth Kandula and Surajit Chaudhuri},
  title     = {Accelerating Machine Learning Inference with Probabilistic Predicates},
  booktitle = {Proceedings of the 2018 International Conference on Management of Data},
  pages     = {1493--1508},
  year      = {2018},
  publisher = {ACM},
  address   = {Houston, TX, USA},
  doi       = {10.1145/3183713.3183751}
}

@inproceedings{zhang2023h2o,
  author    = {Zhenyu Zhang and Ying Sheng and Tianyi Zhou and Tianlong Chen and
               Lianmin Zheng and Ruisi Cai and Zhao Song and Yuandong Tian and
               Christopher R\'{e} and Clark Barrett and Zhangyang Wang and Beidi Chen},
  title     = {{H2O}: Heavy-Hitter Oracle for Efficient Generative Inference of Large Language Models},
  booktitle = {Advances in Neural Information Processing Systems},
  volume    = {36},
  pages     = {34661--34710},
  year      = {2023},
  url       = {https://proceedings.neurips.cc/paper_files/paper/2023/hash/6ceefa7b15572587b78ecfcebb2827f8-Abstract-Conference.html}
}

@inproceedings{liu2023scissorhands,
  author    = {Zichang Liu and Aditya Desai and Fangshuo Liao and Weitao Wang and
               Victor Xie and Zhaozhuo Xu and Anastasios Kyrillidis and
               Anshumali Shrivastava},
  title     = {Scissorhands: Exploiting the Persistence of Importance Hypothesis for {LLM} {KV} Cache Compression at Test Time},
  booktitle = {Advances in Neural Information Processing Systems},
  volume    = {36},
  pages     = {52342--52364},
  year      = {2023},
  url       = {https://proceedings.neurips.cc/paper_files/paper/2023/hash/a452a7c6c463e4ae8fbdc614c6e983e6-Abstract-Conference.html}
}

@inproceedings{gim2024promptcache,
  author    = {In Gim and Guojun Chen and Lee, Seung-seob and Nikhil Sarda and
               Anurag Khandelwal and Lin Zhong},
  title     = {Prompt Cache: Modular Attention Reuse for Low-Latency Inference},
  booktitle = {Proceedings of Machine Learning and Systems},
  volume    = {6},
  pages     = {325--338},
  year      = {2024},
  url       = {https://proceedings.mlsys.org/paper_files/paper/2024/hash/a66caa1703fe34705a4368c3014c1966-Abstract-Conference.html}
}

@inproceedings{yao2025cacheblend,
  author    = {Jiayi Yao and Hanchen Li and Yuhan Liu and Siddhant Ray and Yihua Cheng and
               Qizheng Zhang and Kuntai Du and Shan Lu and Junchen Jiang},
  title     = {{CacheBlend}: Fast Large Language Model Serving for {RAG} with Cached Knowledge Fusion},
  booktitle = {Proceedings of the Twentieth European Conference on Computer Systems},
  pages     = {94--109},
  year      = {2025},
  publisher = {ACM},
  address   = {Rotterdam, Netherlands},
  doi       = {10.1145/3689031.3696098}
}

@inproceedings{zheng2024sglang,
  author    = {Lianmin Zheng and Liangsheng Yin and Zhiqiang Xie and Chuyue Sun and
               Jeff Huang and Cody Hao Yu and Shiyi Cao and Christos Kozyrakis and
               Ion Stoica and Joseph E. Gonzalez and Clark Barrett and Ying Sheng},
  title     = {{SGLang}: Efficient Execution of Structured Language Model Programs},
  booktitle = {Advances in Neural Information Processing Systems},
  volume    = {37},
  pages     = {62557--62583},
  year      = {2024},
  url       = {https://proceedings.neurips.cc/paper_files/paper/2024/hash/724be4472168f31ba1c9ac630f15dec8-Abstract-Conference.html}
}

@article{jiang2023mistral,
  author  = {Albert Q. Jiang and Alexandre Sablayrolles and Arthur Mensch and
             Chris Bamford and Devendra Singh Chaplot and Diego de las Casas and
             Florian Bressand and Gianna Lengyel and Guillaume Lample and
             Lucile Saulnier and L{\'e}lio Renard Lavaud and Marie-Anne Lachaux and
             Pierre Stock and Teven Le Scao and Thibaut Lavril and Thomas Wang and
             Timoth{\'e}e Lacroix and William El Sayed},
  title   = {Mistral 7{B}},
  journal = {arXiv preprint arXiv:2310.06825},
  year    = {2023},
  url     = {https://arxiv.org/abs/2310.06825}
}

@inproceedings{dai2019transformerxl,
  author    = {Zihang Dai and Zhilin Yang and Yiming Yang and Jaime Carbonell and
               Quoc Le and Ruslan Salakhutdinov},
  title     = {Transformer-{XL}: Attentive Language Models beyond a Fixed-Length Context},
  booktitle = {Proceedings of the 57th Annual Meeting of the Association for Computational Linguistics},
  pages     = {2978--2988},
  year      = {2019},
  publisher = {Association for Computational Linguistics},
  address   = {Florence, Italy},
  doi       = {10.18653/v1/P19-1285}
}

@inproceedings{meng2026streamtimer,
  author = {Xiyu Meng and Yuhan Wu and Canran Xiao and Yabo Dong and Duanqing Xu},
  title = {{StreamTimer}: Efficient Inference for Long-Context Time Series Transformers},
  booktitle = {Proceedings of the Thirty-Fifth International Joint Conference on Artificial Intelligence},
  year = {2026},
  pages = {2942--2950},
  publisher = {International Joint Conferences on Artificial Intelligence Organization},
  doi = {10.24963/ijcai.2026/327}
}

@article{pichler2026edge,
  author = {Marco Pichler and Patrick Podest and G{\"u}nter Klambauer and Sepp Hochreiter},
  title = {Time Series Foundation Models on the Edge},
  journal = {arXiv preprint arXiv:2611.30404},
  year = {2026},
  doi = {10.48550/arXiv.2611.30404}
}
\end{document}